%% file: main.tex
\documentclass[10pt,journal,compsoc]{IEEEtran}

\input{config/packages}
\input{config/float_layout}

\input{config/macros}
\input{config/metadata}

\begin{document}

\IEEEtitleabstractindextext{%
\input{sections/abstract}
}
\maketitle
\IEEEdisplaynontitleabstractindextext

\begingroup
\input{config/first_three_layout}
\input{sections/introduction}
\input{sections/related_work}
\input{sections/sec3_theory}
\input{sections/sec4_architecture}
\input{sections/sec5_experiments}
\input{sections/sec6_diagnostics}
\FloatBarrier
\endgroup
\input{sections/conclusion}

\input{config/bibliography}

\end{document}

%% file: config/packages.tex
\usepackage[numbers,sort&compress]{natbib}

\usepackage{adjustbox}
\usepackage{enumitem}
\usepackage[utf8]{inputenc}
\usepackage[T1]{fontenc}
\usepackage{url}
\usepackage{booktabs}
\usepackage{amsfonts}
\usepackage{nicefrac}
\usepackage{microtype}
\SetExpansion[context=references,load=default,stretch=20,shrink=30,step=1]
  {encoding=T1,family=ppl}{}
\usepackage{xcolor}
\usepackage{amsmath}
\usepackage{amssymb}
\usepackage{mathtools}
\usepackage{algorithm}
\usepackage{algorithmic}
\usepackage{graphicx}
\usepackage{placeins}
\usepackage{flafter}
\usepackage{stfloats}
\usepackage{flushend}
\usepackage{amsthm}
\usepackage{hyperref}

\hypersetup{hidelinks}

%% file: config/float_layout.tex
\makeatletter
\newcommand{\NoCurrentPageTopFloats}{%
  \suppressfloats[t]%
  \global\@dbltopnum\z@}
\makeatother

%% file: config/macros.tex
\newtheorem{proposition}{Proposition}
\newtheorem{assumption}{Assumption}

\makeatletter
\renewcommand{\paragraph}{\@startsection{paragraph}{4}{\z@}%
  {1.2ex plus 0.3ex minus 0.2ex}{-0.75em}%
  {\normalfont\normalsize\bfseries}}
\def\@IEEEsectpunct{}
\makeatother

%% file: config/metadata.tex
\title{Manifold Signatures: Detecting AI-Generated Images from Diffusion Inversion Geometry}

\author{Zelin Zhang, Qi Li, \emph{Member, IEEE,} Xiaodong Wu, Lingshuang Liu, \emph{Member, IEEE,} \\Jianbing Ni, \emph{Senior Member, IEEE}, and Mohammad Zulkernine, \emph{Senior Member, IEEE}
  \thanks{Z. Zhang, X. Wu, J. Ni are with the Department of Electrical and Computer Engineering, Queen's University, Kingston, ON K7L 3N6, Canada. Email: \{zelin.zhang, xiaodong.wu, jianbing.ni\}@queensu.ca.}
  \thanks{Q. Li and M. Zulkernine are with the School of Computing, Queen's University, Kingston, ON, K7L 3N6, Canada. Email: \{qi.li, mz\}@queensu.ca.}
  \thanks{L. Liu is with the Department of Electrical and Computer Engineering, University of Waterloo, Waterloo, ON N2L 3G1, Canada. Email: l325liu@uwaterloo.ca.} 
}

%% file: sections/abstract.tex
\begin{abstract}
This paper proposes \textsc{Manifold Signatures}, an AI-generated image detector that uses a frozen diffusion model as a diagnostic probe rather than an image generator. Existing diffusion-based detectors typically collapse the probe response into endpoint reconstruction error, static residual maps, or coarse trajectory summaries. \textsc{Manifold Signatures} instead retains the full deterministic DDIM inversion path from the frozen model and extracts two complementary signatures that preserve the temporal and spatial structure of this shared response. Trajectory posture decomposes each step-wise latent update into components aligned with and orthogonal to the probe's predicted denoising direction, capturing how the probe moves across inversion steps to explain an input image. In parallel, spatial drift preserves round-trip and stage-wise latent residuals across the spatial grid, revealing where localized inconsistencies remain after inversion and reconstruction. Window diagnostics reveal informative early-step posture cues for several mismatched sources, while the tested probe-cognate sources benefit from late-step measurements. Spatial drift supplies complementary evidence by retaining localized latent structures across the grid. Combined through fixed parameter-free log-odds addition, the two streams allow a single frozen probe to generalize across heterogeneous generators without source-specific tuning. Using a training and validation pool of 50K images comprising 25K real ImageNet images and 25K synthetic images from SD~1.4, SD~3.5, and Flux.1, we evaluate transfer across eight held-out open-weight and commercial generators and the cross-dataset Chameleon benchmark. \textsc{Manifold Signatures} achieves a mean AUC of 92.0\% and a mean TPR of 58.3\% at 1\% FPR, outperforming the strongest baseline, DTAD, at 79.6\% and 37.7\%. Controlled diagnostics show that replacing the probe-defined reference axis with random directions degrades posture detection and that temporal windows carry source-dependent detection information. Adding intermediate snapshots improves aggregate AUC over round-trip-only features under the diagnostic protocol.
\end{abstract}

%% file: config/first_three_layout.tex
\setlist[enumerate]{leftmargin=1.5em,labelsep=0.5em,
  itemsep=0.45\baselineskip,topsep=0.4\baselineskip,parsep=0pt,partopsep=0pt}
\setlist[itemize]{leftmargin=1.25em,labelsep=0.5em,
  itemsep=0.45\baselineskip,topsep=0.4\baselineskip,parsep=0pt,partopsep=0pt}
\setlength{\abovedisplayskip}{7pt plus 2pt minus 2pt}
\setlength{\belowdisplayskip}{7pt plus 2pt minus 2pt}
\setlength{\abovedisplayshortskip}{3pt plus 1pt}
\setlength{\belowdisplayshortskip}{5pt plus 2pt minus 1pt}
\setlength{\jot}{3pt}
\setlength{\emergencystretch}{0.6em}
\newcommand{\readingitem}[1]{\par\addvspace{0.55\baselineskip}%
  \noindent\textit{#1}\enspace\ignorespaces}
\newtheoremstyle{firstthree}{7pt plus 2pt minus 1pt}{7pt plus 2pt minus 1pt}%
  {\normalfont}{}{\bfseries}{.}{\newline}%
  {\thmname{#1}\thmnumber{ #2}\thmnote{\normalfont\itshape\ (#3)}}
\makeatletter
\let\th@plain\th@firstthree
\makeatother

\flushbottom

\clubpenalty=3000
\widowpenalty=3000
\displaywidowpenalty=3000
\makeatletter
\@clubpenalty=3000
\makeatother

%% file: sections/introduction.tex
\IEEEraisesectionheading{\section{Introduction}\label{sec:introduction}}

\IEEEPARstart{A}{I-generated} image detectors trained on known synthesis models often lose accuracy when confronted with unseen generators. Shifts in network architecture, autoencoder latent space, sampling schedule, and post-processing alter the forensic cues learned during training. Because these failures depend on the relationship between the test generator and the detector, a cue that cleanly separates one generative family from natural images can weaken or reverse direction on another. Reliable cross-generator transfer therefore requires forensic measurements whose behavior can be analyzed and verified across diverse generator regimes.

Existing detectors draw on two main families of forensic evidence. Feed-forward classifiers learn spatial or frequency-domain artifacts~\cite{qian2020thinking, wang2020cnn, xu2026detecting} or adapt pretrained vision-language representations~\cite{ojha2023towards, radford2021learning}, yet recent benchmarks reveal shortcut learning and latent-prior biases that limit out-of-distribution transfer~\cite{zhou2025breaking, yan2025sanity, qin2025scaling,diao2026vulnerabilities}. Diffusion-probe methods instead measure how a candidate image responds when passed through a fixed pretrained generative model. Within this paradigm, endpoint reconstruction errors~\cite{wang2023dire, ricker2024aeroblade,luo2024lare2}, intermediate step errors and noise features~\cite{ma2023exposing, zhang2025diffusion, liang2025denoising}, learned trajectory representations~\cite{vasilcoiu2025latte, lu2026difcnet,zhang2026falcon}, and local score-derived statistics~\cite{brokman2025manifold} capture different views of the probe response.

Collapsing a probe response into an endpoint reconstruction norm records only discrepancy magnitude while discarding its spatial arrangement, and summing scalar measurements along a trajectory erases their temporal order. Methods that retain intermediate states recover part of this progression, but leave open how each latent update aligns with the probe's own predicted denoising direction and how directional and spatial discrepancies evolve together across the trajectory.

We propose \textsc{Manifold Signatures}, a path-based detector that extracts complementary temporal and spatial signatures from a single frozen diffusion probe (Fig.~\ref{fig:overview}). The frozen model defines a time-indexed vector field over its latent space~\cite{pidstrigach2022score, he2026diffusion}. Given an input image, we run deterministic DDIM inversion~\cite{song2021denoising}, followed by denoising and a second inversion pass, retaining the first inversion trajectory together with both inversion endpoints. At each step, the latent update $\Delta z_t$ and the predicted noise $\epsilon_\theta(z_t, t)$ define our directional and spatial measurements through two readouts.

\begin{itemize}
    \item \textbf{Trajectory posture.} We decompose each latent update into components aligned with and orthogonal to the probe-predicted direction. For an ideal unit reference axis, an exact DDIM identity links the single-step orthogonal update magnitude to a schedule-scaled transverse component of the current latent state, while a second identity expresses step-to-step revisions of the implied clean latent through noise-magnitude changes and reference-axis rotation. By combining per-step directional values, multi-scale temporal summaries, and a scalar round-trip distance, the posture descriptor captures both trajectory evolution and endpoint closure.
    \item \textbf{Spatial drift.} Per-step Euclidean norms summarize global update magnitude but discard where changes occur across the latent grid. We therefore retain the signed and element-wise absolute round-trip residual $z_T^{(1)} - z_T^{(2)}$ alongside signed displacements from intermediate trajectory snapshots to the first inversion endpoint $z_T^{(1)}$. These multi-stage maps preserve spatial layout lost by scalar norms and record how intermediate latent states progress toward the terminal endpoint across the grid.
\end{itemize}

Two lightweight scoring heads map the posture vector and spatial drift tensor to synthetic-origin probabilities, and a fixed parameter-free log-odds addition rule combines their outputs. Because both streams reuse the same cached inversion, denoising, and re-inversion passes, joint scoring requires no additional diffusion-model evaluations or learned gating weights.

\input{figures/fig_overview_revision}

For the main evaluation, the training and validation pool contains 50K images: 25K real ImageNet~\cite{deng2009imagenet} images and 25K synthetic images from SD~1.4, SD~3.5, and Flux.1. The pool is partitioned into 40K training images and 10K validation images. The held-out evaluation covers Midjourney~v5, SD~1.5 and Wukong from GenImage~\cite{zhu2023genimage}, together with SDXL; DALL-E~3, Imagen~4, Midjourney~v7, and GPT-Image~1.5 from OpenFake~\cite{livernoche2025openfake}; and the Chameleon benchmark~\cite{yan2025sanity}. Without target-source tuning, \textsc{Manifold Signatures} reaches 92.0\% mean AUC and 58.3\% mean true positive rate (TPR) at 1\% false positive rate (FPR), compared with 79.6\% and 37.7\% for the strongest baseline, DTAD~\cite{liang2025denoising}. The codes are available at \href{https://anonymous.4open.science/r/probe-trajectory-detection-313D/}{this repository}.

\noindent\textbf{Contributions.}
\begin{enumerate}
    \item We construct temporal trajectory posture and multi-stage spatial drift from the shared response of a frozen diffusion probe, pairing lightweight scoring heads with fixed parameter-free log-odds fusion.
    \item We derive exact single-step transverse and cross-step clean-revision identities for DDIM inversion, analyze the information lost by temporal sums and spatial norms, and establish the local conditions under which orthogonal posture tracks tangential motion.
    \item We demonstrate strong cross-generator and cross-dataset detection across nine unseen evaluation sources against nine state-of-the-art baselines, including high-specificity detection at 1\% FPR and robustness under JPEG compression.
    \item We validate the underlying mechanisms through random-frame controls, double-precision algebraic audits, trajectory-length and step-window sweeps, snapshot placement ablations, and comparisons between UNet and Diffusion Transformer probes.
\end{enumerate}

The remainder of this paper is organized as follows: Section~\ref{sec:theory} derives the exact single-step and cross-step DDIM identities, characterizes the information lost under temporal aggregation and spatial norm reductions, and formulates a conditional local geometric interpretation of the directional readout. Section~\ref{sec:architecture} specifies the stabilized projections, multi-scale feature construction, and scoring heads. Section~\ref{sec:experiments} presents the main evaluation of \textsc{Manifold Signatures}.
Section~\ref{sec:diagnostics} investigates the representation through random-frame controls, single-step algebraic audits, inversion-window sweeps, snapshot ablations, and cross-architecture comparisons between UNet (SD~1.4) and Diffusion Transformer (PixArt-$\Sigma$) probes.

%% file: figures/fig_overview_revision.tex
\begin{figure*}[!t]
    \centering
    \includegraphics[width=\textwidth]{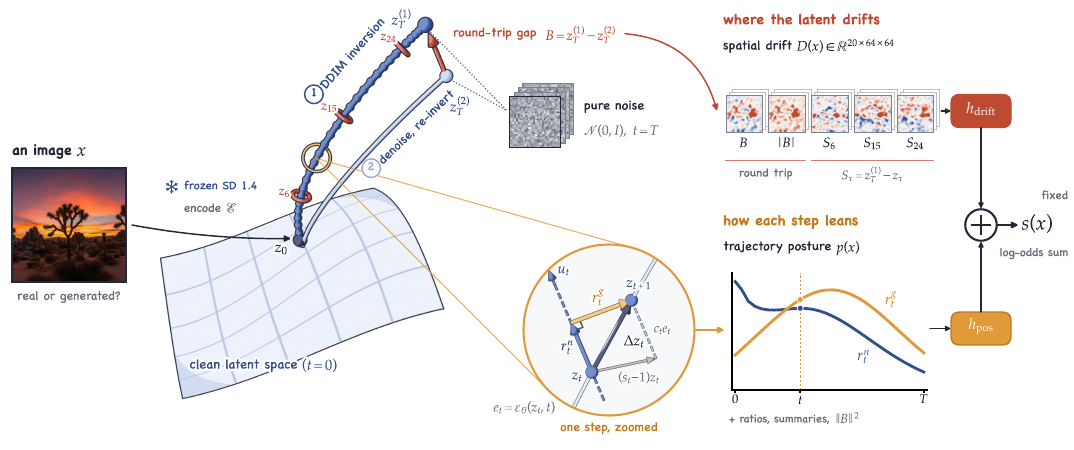}
    \caption{\textbf{Overview of \textsc{Manifold Signatures}.} \textbf{(A) Shared probe response.} A frozen diffusion probe runs deterministic DDIM inversion from $z_0$ to $z_T^{(1)}$, followed by denoising and a second inversion to $z_T^{(2)}$. At each first-inversion step, the latent update $\Delta z_t = z_{t+1} - z_t$ is decomposed relative to the probe-predicted direction. \textbf{(B) Temporal and spatial readouts.} (1) Trajectory posture retains per-step directional measurements, multi-scale temporal summaries, and a scalar round-trip distance, grounded in exact DDIM identities under an ideal unit axis and extracted via a denominator-stabilized projection. (2) Spatial drift retains signed and element-wise absolute round-trip residuals together with signed displacements from intermediate snapshots to the first inversion endpoint. (3) Two lightweight heads score the representations, and fixed log-odds addition produces the final score $s(x)$.}
    \label{fig:overview}
\end{figure*}

%% file: sections/related_work.tex
\section{Related Work}\label{sec:related_work}

\subsection{Generalizable AI-Generated Image Detection}
Early forensic detectors trained convolutional classifiers on GAN-generated images using spatial statistics~\cite{wang2020cnn} or frequency-domain cues~\cite{qian2020thinking}. Subsequent work improved cross-generator transfer by leveraging frozen vision-language encoders such as CLIP~\cite{ojha2023towards, radford2021learning}, modeling local pixel dependencies introduced by upsampling operations~\cite{tan2024rethinking}, or combining semantic and texture representations~\cite{yan2025sanity}. Along another direction, DRCT~\cite{chen2024drct} uses diffusion reconstruction to construct hard contrastive training pairs.

Recent benchmarks including GenImage~\cite{zhu2023genimage}, OpenFake~\cite{livernoche2025openfake}, and Chameleon~\cite{yan2025sanity} evaluate transfer across unseen generators and real-world distribution shifts. Diagnostic studies on these benchmarks reveal latent-prior shortcuts~\cite{zhou2025breaking} and source-dependent feature shifts~\cite{qin2025scaling} that degrade out-of-distribution generalization. While our detector also trains lightweight classifiers on labeled examples, its inputs are structured dynamical measurements extracted from a shared frozen diffusion probe, allowing us to examine how detection evidence shifts across generator families, inversion stages, and probe architectures.

\subsection{Diffusion Probes as Forensic Measurements}
Pretrained diffusion models support a variety of reconstruction-based forensic measurements. DIRE~\cite{wang2023dire} measures pixel-space discrepancy after DDIM inversion and reconstruction, AEROBLADE~\cite{ricker2024aeroblade} computes autoencoder reconstruction error without invoking the denoising backbone, and $\text{LaRE}^2$~\cite{luo2024lare2} measures reconstruction error directly in latent space. These methods differ in both computational cost and feature representation, and an endpoint reconstruction comparison does not require retaining a full inversion trajectory.

A growing line of work inspects intermediate diffusion responses along the trajectory. SeDID~\cite{ma2023exposing} evaluates prediction errors at selected diffusion steps, DNF~\cite{zhang2025diffusion} aggregates diffusion-noise features, and DTAD~\cite{liang2025denoising} tracks feature similarities between the input image and intermediate outputs along a simulated denoising process. More recently, LATTE~\cite{vasilcoiu2025latte} learns sequence representations from latent embeddings sampled across denoising steps, while DIFC-Net~\cite{lu2026difcnet} fuses spatial reconstruction discrepancies with latent trajectory features through a learned adaptive gating module. From a score-function perspective, MIBD~\cite{brokman2025manifold} estimates local score-derived statistics to detect manifold bias.

Although prior methods already sample intermediate states and combine spatial and trajectory cues, our approach differs in both how the trajectory is measured and how the streams are combined. We decompose each latent update relative to the probe's own predicted denoising axis, pair the resulting temporal posture features with multi-stage spatial drift maps, and aggregate the two stream scores through a fixed parameter-free log-odds rule. Exact DDIM identities characterize what the directional projection measures at each step, while controlled ablations isolate the empirical contribution of each component.

\subsection{Geometric Views of Diffusion Dynamics}
Geometric analyses of score-based generative models motivate examining the direction of diffusion updates. Pidstrigach~\cite{pidstrigach2022score} established conditions under which score-based models recover the support of the data distribution, and He et al.~\cite{he2026diffusion} characterized trajectories near smoothed empirical log-density ridges through a reach-align-slide decomposition. Related theoretical studies on diffusion generalization and denoising~\cite{bonnaire2025why, li2025back, ye2026provable} further analyze how the learned vector field depends on training data geometry and network parameterization.

While these theoretical results motivate inspecting update directions, natural images and frozen probes do not strictly satisfy idealized manifold assumptions. Section~\ref{sec:theory} therefore separates exact DDIM update identities under an ideal unit reference axis from a conditional local geometric model, while Section~\ref{sec:architecture} specifies the denominator-stabilized projection used in feature extraction.

\subsection{Position of This Work}
Our methodology advances diffusion-probe detection across three dimensions.

\noindent\textbf{Directional measurements.} Rather than relying on undifferentiated error norms or black-box trajectory embeddings, we decompose each latent update relative to the probe's current noise prediction. An exact single-step identity relates the orthogonal update magnitude to a schedule-scaled transverse component of the current latent state, and a cross-step identity separates noise-magnitude variation from reference-axis rotation in consecutive clean-latent estimates.

\noindent\textbf{Retained structure and fixed fusion.} The posture descriptor preserves per-step directional coordinates and multi-scale temporal summaries alongside an appended round-trip scalar. In parallel, the spatial drift tensor preserves signed and element-wise absolute round-trip residuals together with signed stage-wise displacements across the latent grid. Retaining temporal chronology and spatial grid layout avoids the information loss caused by global sums and scalar norms, and our fixed log-odds addition rule combines both streams without learned adaptive gating such as that used in DIFC-Net~\cite{lu2026difcnet}.

\noindent\textbf{Tests of the representation.} Beyond benchmark AUC and low-FPR sensitivity, we evaluate the representation by comparing probe-predicted and random reference axes, auditing single-step algebraic identities in double precision, sweeping trajectory lengths and temporal windows, ablating intermediate snapshot placements, and comparing UNet and Diffusion Transformer probes under controlled linear-probe protocols.

%% file: sections/sec3_theory.tex
\section{Probe-Response Dynamics and Analytical Framework}\label{sec:theory}

Let $x$ be an input image with binary label $y \in \{0, 1\}$, where $0$ denotes a real image and $1$ denotes a synthetic image. A forensic detector maps $x$ to a score $s(x) \in [0, 1]$, where larger values indicate stronger evidence of synthetic origin. Training uses real images and synthetic images from a finite set of known generators, whereas evaluation tests generalization to unseen generators and cross-dataset shifts.

\textsc{Manifold Signatures} treats a frozen diffusion model as a shared dynamical measurement system. We first define the probe response and establish exact algebraic identities for its directional readouts. We then characterize the information lost under temporal aggregation and spatial norm reductions to motivate our dual-stream representation. We conclude the section with a conditional local geometric interpretation of the orthogonal readout and formulate three empirical questions regarding generator-dependent response regimes.

\subsection{A Shared Frozen-Probe Measurement System}\label{subsec:shared_probe}
The diagnostic probe $\mathcal{P} = (\mathcal{E}, \epsilon_\theta)$ consists of a frozen variational autoencoder (VAE) encoder $\mathcal{E}$ and a frozen denoising network $\epsilon_\theta$. Using Stable Diffusion v1.4~\cite{rombach2022high} as the default probe, a $512 \times 512$ RGB input image $x$ is mapped into the latent space $\mathbb{R}^{4 \times 64 \times 64}$, which we identify with $\mathbb{R}^d$. To prevent resolution-induced shortcuts, we apply a uniform strict-crop preprocessing policy across all sources by converting inputs to RGB, retaining images whose shorter side is at least 512 pixels, and center-cropping to $512 \times 512$ without upscaling. The initial latent state is given by
\begin{equation}
    z_0 = 0.18215\,\mathcal{E}(x),
    \label{eq:latent_encoding}
\end{equation}
where $\mathcal{E}(x)$ denotes the deterministic latent output of the frozen VAE encoder and $0.18215$ is the standard SD~1.4 scaling constant. The encoder, null text conditioning, and noise schedule remain fixed across all inputs.

Starting from $z_0$, deterministic DDIM inversion~\cite{song2021denoising} executes $T$ steps to produce a sequence of latent states and the first inversion endpoint $z_T^{(1)} := z_T$. The same frozen probe then denoises $z_T^{(1)}$ back to clean latent space and re-inverts the reconstructed latent to produce a second inversion endpoint $z_T^{(2)}$. Writing $e_t := \epsilon_\theta(z_t, t)$ for the predicted noise and $\Delta z_t := z_{t+1} - z_t$ for the forward inversion update at step $t$, the shared probe response is defined by the mapping
\begin{equation}
    x \mapsto \mathcal{R}_{\mathcal{P}}(x) := \Big(\big\{(z_t, \Delta z_t, e_t)\big\}_{t=0}^{T-1},\, z_T^{(1)},\, z_T^{(2)}\Big).
    \label{eq:shared_response}
\end{equation}
This trajectory-and-endpoint response provides a unified frame of reference for comparing images from unknown generators without assuming that arbitrary inputs lie on a low-dimensional manifold or that inversion implements an optimal transport map.

\subsection{Exact Identities for the Posture Readout}\label{subsec:exact_identities}
Let $\bar{\alpha}_0, \dots, \bar{\alpha}_T \in (0, 1]$ denote the cumulative noise schedule coefficients, where $\bar{\alpha}_{t+1} < \bar{\alpha}_t$ for each active inversion transition. At step $t$, deterministic DDIM inversion forms the implied clean-latent estimate $\hat{x}_0^{(t)}$ and updates the state via
\begin{equation}
\begin{aligned}
\hat{x}_0^{(t)} &:= \frac{z_t-\sqrt{1-\bar\alpha_t}\,e_t}{\sqrt{\bar\alpha_t}},\\
    z_{t+1} &= \sqrt{\bar\alpha_{t+1}}\,\hat{x}_0^{(t)}+\sqrt{1-\bar\alpha_{t+1}}\,e_t.
\end{aligned}
\label{eq:ddim_rule}
\end{equation}
Substituting $\hat{x}_0^{(t)}$ into the state update shows that $\Delta z_t$ takes the affine form
\begin{equation}
    \Delta z_t = (s_t - 1)z_t + c_t e_t,
    \label{eq:affine_update}
\end{equation}
with schedule coefficients on active transitions
\begin{equation}
\begin{aligned}
s_t &:= \sqrt{\bar\alpha_{t+1}/\bar\alpha_t}\in(0,1),\\
    c_t &:= \sqrt{1-\bar\alpha_{t+1}}-s_t\sqrt{1-\bar\alpha_t}>0.
\end{aligned}
\label{eq:schedule_coeffs}
\end{equation}
In the cached $T = 30$ schedule used here, the 29 active inversion transitions are indexed by $t = 0,\ldots,28$, with $\bar{\alpha}_{t+1} < \bar{\alpha}_t$ and $c_t > 0$. A repeated terminal schedule level at $t = 29$ yields $s_t = 1$, $c_t = 0$, and a zero update $\Delta z_t = 0$. Window tables and the prefix-length plot use one-based step numbers $k := t + 1$, so the active transitions are displayed as steps $1$--$29$ and the terminal hold update as step $30$. The step-wise diagnostic plot retains the zero-based index $t$.

At each step with nonzero predicted noise $\|e_t\| > 0$, the probe supplies an ideal unit reference axis $u_t := e_t / \|e_t\|$. For any unit vector $u \in \mathbb{R}^d$, we define the aligned and orthogonal projection operators under the standard Euclidean (Frobenius) inner product and norm by
\begin{equation}
    P_u(v) := \langle v, u \rangle u, \qquad P_u^\perp(v) := v - P_u(v).
    \label{eq:projectors}
\end{equation}
Projecting the latent update $\Delta z_t$ onto $u_t$ yields the ideal directional components and four per-step scalar readouts
\begin{equation}
\begin{aligned}
    \Delta z_t^\parallel &:= P_{u_t}(\Delta z_t),\\
    \Delta z_t^\perp &:= P_{u_t}^\perp(\Delta z_t).
\end{aligned}
\label{eq:ideal_components}
\end{equation}
\begin{equation}
\begin{aligned}
    r_t^n&:=\|\Delta z_t^\parallel\|, & r_t^g&:=\|\Delta z_t^\perp\|,\\
    r_t^{\mathrm{tot}}&:=\|\Delta z_t\|, & \tilde c_t&:=\frac{r_t^n}{r_t^{\mathrm{tot}}+\epsilon}.
\end{aligned}
\label{eq:ideal_scalars}
\end{equation}
where $\epsilon > 0$ stabilizes the scalar ratio. Section~\ref{subsec:posture_stream} relates these ideal unit-axis quantities to the denominator-stabilized projections used during feature extraction.

\begin{proposition}[Single-Step and Cross-Step Identities]\label{prop:exact_identities}
Under the DDIM update rule in Eq.~\eqref{eq:ddim_rule}, the following exact relations hold without any manifold assumption.

\noindent\textbf{Single step.} For any step $0 \le t \le T - 1$ with $e_t \neq 0$,
\begin{equation}
    \Delta z_t^\perp = (s_t - 1)P_{u_t}^\perp(z_t), \qquad r_t^g = (1 - s_t)\|P_{u_t}^\perp(z_t)\|.
    \label{eq:single_step_identity}
\end{equation}
In the scale-normalized coordinates $y_t := z_t / \sqrt{\bar{\alpha}_t}$ with $q_t := \sqrt{(1 - \bar{\alpha}_t) / \bar{\alpha}_t}$, the update $\Delta y_t := y_{t+1} - y_t$ satisfies
\begin{equation}
    \Delta y_t = (q_{t+1} - q_t)e_t, \qquad P_{u_t}^\perp(\Delta y_t) = 0.
    \label{eq:rescaled_identity}
\end{equation}

\noindent\textbf{Consecutive steps.} For any $0 \le t \le T - 2$, consecutive implied clean-latent estimates satisfy
\begin{equation}
    \Delta\hat{x}_0^{(t)} := \hat{x}_0^{(t+1)} - \hat{x}_0^{(t)} = q_{t+1}(e_t - e_{t+1}).
    \label{eq:clean_revision}
\end{equation}
If both $e_t$ and $e_{t+1}$ are nonzero, writing $m_t := \|e_t\|$ and $\kappa_t := \langle u_t, u_{t+1} \rangle$ yields
\begin{equation}
    \|\Delta\hat{x}_0^{(t)}\|^2 = q_{t+1}^2\big[(m_t - m_{t+1})^2 + 2m_t m_{t+1}(1 - \kappa_t)\big].
    \label{eq:clean_revision_norm}
\end{equation}
\end{proposition}

\noindent\textit{Proof.} Applying $P_{u_t}^\perp$ to Eq.~\eqref{eq:affine_update} annihilates $c_t e_t$ because $e_t$ is parallel to $u_t$, and taking Euclidean norms gives Eq.~\eqref{eq:single_step_identity}. Dividing the second relation in Eq.~\eqref{eq:ddim_rule} by $\sqrt{\bar{\alpha}_{t+1}}$ yields $y_{t+1} = \hat{x}_0^{(t)} + q_{t+1}e_t = y_t + (q_{t+1} - q_t)e_t$, which proves Eq.~\eqref{eq:rescaled_identity} and shows that the rescaled update $\Delta y_t$, rather than the state $z_t$ itself, is strictly parallel to $u_t$. Equating the two expressions for $z_{t+1}$ in terms of $\hat{x}_0^{(t)}$ and $\hat{x}_0^{(t+1)}$ gives $\sqrt{\bar{\alpha}_{t+1}}\,\Delta\hat{x}_0^{(t)} = \sqrt{1 - \bar{\alpha}_{t+1}}(e_t - e_{t+1})$. Dividing by $\sqrt{\bar{\alpha}_{t+1}}$ establishes Eq.~\eqref{eq:clean_revision}, and expanding $\|m_t u_t - m_{t+1} u_{t+1}\|^2$ yields Eq.~\eqref{eq:clean_revision_norm}. \hfill $\square$

\smallskip
\noindent\textbf{What these identities explain.} Equation~\eqref{eq:single_step_identity} shows that the single-step orthogonal magnitude $r_t^g$ measures the transverse component of the current latent state relative to the instantaneous probe axis, weighted by the schedule factor $1 - s_t$. Across consecutive steps, Eq.~\eqref{eq:clean_revision_norm} shows that revisions to the implied clean-latent estimate are governed jointly by step-to-step changes in predicted noise magnitude and by the turning cosine $\kappa_t$ of the probe axis. While $\kappa_t$ itself is invariant under orthogonal coordinate transformations, first differences of the four scalar readouts in Eq.~\eqref{eq:ideal_scalars} reflect the combined influence of axis rotation, latent state evolution, and schedule scaling.

The isolated effect of reference-axis rotation appears directly in the rescaled transverse vector. Defining the orthogonal projector $Q_t := I - u_t u_t^\top$ and the rescaled transverse state $R_t := Q_t y_t$, Eq.~\eqref{eq:rescaled_identity} implies $Q_t(y_{t+1} - y_t) = 0$ and hence
\begin{equation}
    R_{t+1} - R_t = (Q_{t+1} - Q_t)y_{t+1}.
    \label{eq:transverse_rotation}
\end{equation}
The change in the rescaled transverse state equals the action of the projector change on the next state. In particular, a fixed projector yields a fixed rescaled transverse state. Section~\ref{subsec:coord_audit} verifies the single-step algebraic identities in Proposition~\ref{prop:exact_identities} to machine precision across cached trajectories.

\subsection[Information Lost by Temporal and Spatial Compression]{Information Lost by Temporal\\and Spatial Compression}\label{subsec:compression_loss}
Two standard reductions of the shared response $\mathcal{R}_{\mathcal{P}}(x)$ discard structural information that our dual-stream signatures are designed to preserve.

\noindent\textbf{Temporal aggregation loses ordering.} Define the cumulative orthogonal and total update magnitudes $\mathcal{E}_\perp := \sum_t r_t^g$ and $\mathcal{E}_{\mathrm{tot}} := \sum_t r_t^{\mathrm{tot}}$. Whenever $\mathcal{E}_{\mathrm{tot}} > 0$, the global orthogonal ratio $\bar{r}^g := \mathcal{E}_\perp / \mathcal{E}_{\mathrm{tot}}$ is invariant to any common permutation of the step indices. Collapsing the sequence into a single path sum therefore erases whether directional deviations occur during early low-noise steps or late near-prior steps, as well as local step-to-step differences and trajectory slopes. Our temporal posture descriptor $p(x)$ preserves this chronological structure by retaining full per-step sequences alongside multi-scale window statistics.

\noindent\textbf{Norm reduction loses spatial arrangement.} Computing Euclidean norms collapses each $4 \times 64 \times 64$ latent tensor into a single non-negative scalar that is invariant to sign flips and spatial coordinate permutations. Scalar norms therefore discard where across the image grid the probe response fails to close or drifts across stages. Our spatial drift tensor $D(x)$ preserves this spatial layout on the $64 \times 64$ latent grid by retaining the signed and absolute round-trip discrepancy $z_T^{(1)} - z_T^{(2)}$ together with signed intermediate stage-wise displacements $z_T^{(1)} - z_\tau$.

Whether retaining this temporal ordering in $p(x)$ and spatial layout in $D(x)$ improves forensic discrimination is tested directly by the step-window and snapshot ablations in Section~\ref{sec:diagnostics}.

\subsection{Conditional Local Geometry and Empirical Source Regimes}\label{subsec:local_geometry}
While Proposition~\ref{prop:exact_identities} characterizes the exact algebra of the implemented DDIM updates, a conditional local geometric model clarifies when the orthogonal readout $r_t^g$ approximates tangential motion along a probe-supported structure. Although theoretical analyses of score-based diffusion and log-density ridges~\cite{pidstrigach2022score, he2026diffusion} motivate this perspective, we state the required local conditions explicitly below rather than assuming they follow automatically from the DDIM rule.

\noindent\textbf{A local reference geometry.} Suppose that at step $t$, a smooth probe-supported reference ridge $\mathcal{M}_t \subset \mathbb{R}^d$ admits a tubular neighborhood $U_t$ equipped with a unique nearest-point projection $\Pi_t \colon U_t \to \mathcal{M}_t$. For any off-ridge state $z_t \in U_t \setminus \mathcal{M}_t$, let $T_t$ denote the tangent space to $\mathcal{M}_t$ at $\Pi_t(z_t)$ and define the unit radial normal vector
\begin{equation}
    n_t := \frac{z_t - \Pi_t(z_t)}{\|z_t - \Pi_t(z_t)\|}.
    \label{eq:radial_normal}
\end{equation}
Even though an ideal noise predictor is proportional to the negative score of the smoothed data distribution~\cite{ho2020denoising}, proportionality to the score does not by itself guarantee alignment with the geometric normal $n_t$. We therefore state the required normal-axis bridge explicitly.

\begin{assumption}[Local Normal-Axis Bridge]\label{assump:normal_bridge}
At the steps and off-ridge states $z_t \in U_t \setminus \mathcal{M}_t$ under consideration, the predicted noise is nonzero ($e_t \neq 0$) and the unit probe axis $u_t = e_t / \|e_t\|$ satisfies
\begin{equation}
\begin{aligned}
\|P_{T_t}(u_t)\|&\le\lambda_t,\qquad \|P_{u_t}^\perp(n_t)\|\le\eta_t,\\
    0&\le\lambda_t<1,\qquad 0\le\eta_t<1.
\end{aligned}
\label{eq:normal_bridge}
\end{equation}
\end{assumption}
Both bounds in Eq.~\eqref{eq:normal_bridge} are invariant to sign flips of $u_t$ and express bounded tangent leakage together with approximate alignment between the probe axis $u_t$ and the local normal $n_t$. As a concrete sufficient condition, if $v_t^*$ is a unit score direction with tangent leakage $\|P_{T_t}(v_t^*)\| \le \gamma_t$ and normal residual $\|P_{v_t^*}^\perp(n_t)\| \le \beta_t < 1$, and if the probe approximation error satisfies $\|u_t - v_t^*\| \le \rho_t$ with $\gamma_t + \rho_t < 1$ and $\rho_t < \sqrt{1 - \beta_t^2}$, then non-expansiveness of orthogonal projections and the bound $|\langle n_t, u_t \rangle| \ge \sqrt{1 - \beta_t^2} - \rho_t > 0$ yield the valid constants
\begin{equation}
\begin{aligned}
\lambda_t&=\gamma_t+\rho_t,\\
    \eta_t&=\sqrt{1-\big(\sqrt{1-\beta_t^2}-\rho_t\big)^2}.
\end{aligned}
\label{eq:bridge_constants}
\end{equation}
These constants specify sufficient local conditions for the geometric interpretation and do not need to be estimated by the detector.

Decomposing the update $\Delta z_t$ under the orthogonal direct sum $\mathbb{R}^d = \mathrm{span}(n_t) \oplus T_t \oplus W_t$ gives
\begin{equation}
\begin{aligned}
\Delta z_t&=a_tn_t+b_t+\xi_t,\\
    a_t&:=\langle\Delta z_t,n_t\rangle,\\
    b_t&:=P_{T_t}(\Delta z_t),\qquad \xi_t\in W_t.
\end{aligned}
\label{eq:update_splitting}
\end{equation}
where $\xi_t$ denotes the remaining normal component orthogonal to $n_t$.

\begin{proposition}[Local Bounds on Orthogonal Posture]\label{prop:local_bounds}
Under Assumption~\ref{assump:normal_bridge}, define the residual bound $\delta_t := |a_t|\eta_t + \|\xi_t\|$. The single-step orthogonal posture magnitude $r_t^g$ satisfies
\begin{equation}
    \sqrt{1 - \lambda_t^2}\,\|b_t\| - \delta_t \le r_t^g \le \|b_t\| + \delta_t.
    \label{eq:local_bounds}
\end{equation}
\end{proposition}

\noindent\textit{Proof.} Because $b_t \in T_t$, the Cauchy-Schwarz inequality and Assumption~\ref{assump:normal_bridge} give $|\langle b_t, u_t \rangle| = |\langle b_t, P_{T_t}(u_t) \rangle| \le \lambda_t \|b_t\|$, which implies $\sqrt{1 - \lambda_t^2}\,\|b_t\| \le \|P_{u_t}^\perp(b_t)\| \le \|b_t\|$. Under $P_{u_t}^\perp$, the sum $a_t n_t + \xi_t$ has norm bounded above by $|a_t|\,\|P_{u_t}^\perp(n_t)\| + \|P_{u_t}^\perp(\xi_t)\| \le |a_t|\eta_t + \|\xi_t\| = \delta_t$. Applying the triangle and reverse triangle inequalities to $P_{u_t}^\perp(\Delta z_t) = P_{u_t}^\perp(b_t) + P_{u_t}^\perp(a_t n_t + \xi_t)$ establishes Eq.~\eqref{eq:local_bounds}. \hfill $\square$

\smallskip
Proposition~\ref{prop:local_bounds} shows that when the probe axis aligns closely with the local normal, the orthogonal readout $r_t^g$ tracks the tangential update magnitude $\|b_t\|$ up to controlled normal residuals. These local bounds clarify the geometric meaning of the projection without prescribing an a priori detection ordering between real and synthetic distributions across arbitrary generators.

\noindent\textbf{Source regimes and testable empirical questions.} In practice, the temporal and spatial components of $\mathcal{R}_{\mathcal{P}}(x)$ carry source-dependent detection evidence. We use source-probe cognacy to describe known sharing of the probe's latent autoencoder, backbone architecture, or training lineage. Window diagnostics reveal informative early-step posture cues for several mismatched sources, while the tested probe-cognate sources benefit from late high-noise inversion measurements. Spatial drift supplies complementary evidence by retaining localized round-trip and stage-wise latent structures across the grid. In particular, a near-chance global ratio $\bar{r}^g$ does not imply that the full posture vector $p(x)$ is uninformative, since $p(x)$ also preserves step-wise timing contrasts and terminal round-trip closure.

This framework motivates three empirical questions that guide our diagnostic experiments in Sections~\ref{sec:experiments} and~\ref{sec:diagnostics}.
\begin{itemize}
    \item \textbf{P1 (Probe-frame information).} Does decomposing updates relative to the probe-predicted axis provide stronger discriminative evidence than projecting onto random unit directions along the same trajectories?
    \item \textbf{P2 (Temporal distribution).} How do probe-cognate and mismatched generators shift global posture summaries, and in which inversion windows do raw per-step posture features best separate real and synthetic inputs?
    \item \textbf{P3 (Spatial complementarity).} Do intermediate stage-wise spatial displacement maps improve upon endpoint round-trip residuals alone, and does combining posture and drift improve aggregate detection across diverse generator regimes?
\end{itemize}

%% file: sections/sec4_architecture.tex
\section{Signature Construction and Learning Framework}\label{sec:architecture}

\textsc{Manifold Signatures} transforms the shared probe response $\mathcal{R}_{\mathcal{P}}(x)$ into a temporal posture descriptor $p(x)$ and a spatial drift tensor $D(x)$. Two lightweight scoring heads map these representations to synthetic-origin probabilities, and a fixed parameter-free log-odds rule combines their outputs while the diffusion probe remains frozen throughout training and inference.

\subsection{Temporal Readout and Trajectory Posture}\label{subsec:posture_stream}
Across each of the $T$ inversion updates (with default horizon $T = 30$), feature extraction uses the denominator-stabilized probe direction
\begin{equation}
    \hat{\epsilon}_t := \frac{e_t}{\|e_t\| + \epsilon}.
    \label{eq:stabilized_axis}
\end{equation}
Projecting the latent update $\Delta z_t$ onto $\hat{\epsilon}_t$ yields the numerical directional components and four step-wise scalar readouts
\begin{equation}
\begin{aligned}
    \widehat{\Delta z}_t^\parallel&:=\langle\Delta z_t,\hat\epsilon_t\rangle\hat\epsilon_t,\\
    \widehat{\Delta z}_t^\perp&:=\Delta z_t-\widehat{\Delta z}_t^\parallel.
\end{aligned}
\label{eq:stabilized_components}
\end{equation}
\begin{equation}
\begin{aligned}
    \hat r_t^n&:=\|\widehat{\Delta z}_t^\parallel\|, & \hat r_t^g&:=\|\widehat{\Delta z}_t^\perp\|,\\
    \hat r_t^{\mathrm{tot}}&:=\|\Delta z_t\|, & \hat{\tilde c}_t&:=\frac{\hat r_t^n}{\hat r_t^{\mathrm{tot}}+\epsilon}.
\end{aligned}
\label{eq:stabilized_scalars}
\end{equation}
For any step with nonzero predicted noise $e_t$, writing $\hat{\epsilon}_t = k_t u_t$ with $k_t := \|e_t\| / (\|e_t\| + \epsilon)$ shows that the stabilized decomposition approximates the ideal unit-axis orthogonal projection in Section~\ref{subsec:exact_identities} with discrepancy bounded by
\begin{equation}
    \|\widehat{\Delta z}_t^\perp - \Delta z_t^\perp\| \le (1 - k_t^2)\|\Delta z_t\|.
    \label{eq:stabilization_error}
\end{equation}
This stabilization avoids division by near-zero norms when predicted noise magnitudes are small while remaining indistinguishable from the exact unit projection across normal operating steps.

\input{figures/fig_posture_architecture}

\noindent\textbf{Retaining temporal structure.} Partitioning the 29 active inversion transitions of the $T = 30$ schedule into early ($k \in [1, 10]$), middle ($k \in [11, 20]$), and late ($k \in [21, 29]$) windows, where $k := t + 1$ is the one-based step number defined in Section~\ref{subsec:exact_identities}, we construct the posture descriptor $p(x)$ from each of the four scalar sequences in Eq.~\eqref{eq:stabilized_scalars} by concatenating six multi-scale feature groups.
\begin{enumerate}
    \item Per-step values across all $T$ updates, including the terminal hold update, preserving full step-wise temporal resolution.
    \item First differences between consecutive steps, capturing local velocity changes alongside cross-step frame rotation.
    \item Means and standard deviations within the mid-inversion window ($k \in [11, 20]$), where single-step separation peaks on mismatched sources (shaded band in Fig.~\ref{fig:posture_dynamics}).
    \item Full-path means and standard deviations summarizing global trajectory magnitude.
    \item Linear regression slopes fitted against the inversion-step index $k$.
    \item Differences and ratios between early-stage ($k \in [1, 10]$) and late-stage ($k \in [21, 29]$) window summaries.
\end{enumerate}
Appending the scalar round-trip endpoint distance $\|z_T^{(1)} - z_T^{(2)}\|^2$ to these trajectory statistics allows $p(x)$ to jointly capture multi-scale directional dynamics and terminal cycle closure. Figure~\ref{fig:posture_dynamics} illustrates how single-step separability varies across the inversion path, while the prefix and disjoint-window linear probes in Section~\ref{subsec:window_ablation} isolate the discriminative contribution of raw per-step posture coordinates without engineered window summaries or the round-trip scalar.

\subsection{Spatial Readout and Multi-Stage Drift}\label{subsec:drift_stream}
While $p(x)$ summarizes directional behavior over time, per-step Euclidean norms discard where latent changes occur across the $64 \times 64$ spatial grid. During the first inversion pass, we cache three intermediate latent snapshots at $\mathcal{T}_{\mathrm{snap}} = \{6, 15, 24\}$ for $T = 30$, spanning early, middle, and late inversion stages, and compute the round-trip residual and stage-wise displacement maps
\begin{align}
    B(x) &:= z_T^{(1)} - z_T^{(2)}, \label{eq:roundtrip_map} \\
    S_\tau(x) &:= z_T^{(1)} - z_\tau, \qquad \tau \in \mathcal{T}_{\mathrm{snap}}. \label{eq:stagewise_map}
\end{align}
Each map contains four latent channels. Concatenating the signed and element-wise absolute round-trip maps (eight channels) with the three signed stage-wise displacement maps (twelve channels) along the channel axis produces the spatial drift tensor
\begin{equation}
    D(x) := \mathrm{Concat}\big(B,\, |B|,\, S_6,\, S_{15},\, S_{24}\big) \in \mathbb{R}^{20 \times 64 \times 64}.
    \label{eq:drift_tensor}
\end{equation}
The round-trip channels record where the inversion-denoising cycle fails to close across the latent grid, while the stage-wise maps record how intermediate latent states progress spatially toward the first inversion endpoint $z_T^{(1)}$. Section~\ref{subsec:snapshot_ablation} evaluates the contribution of these intermediate maps across alternative snapshot placements.

\subsection{Scoring Heads and Fixed Log-Odds Fusion}\label{subsec:fusion}
Two lightweight heads map the temporal and spatial representations to synthetic-image scores in $(0, 1)$ via
\begin{equation}
\begin{aligned}
s_{\mathrm{pos}}&=h_{\mathrm{pos}}\big(p(x)\big),\\
    s_{\mathrm{drift}}&=h_{\mathrm{drift}}\big(D(x)\big).
\end{aligned}
\label{eq:scoring_heads}
\end{equation}
where $h_{\mathrm{pos}}$ is a compact multilayer perceptron classifier acting on the standardized posture vector $p(x)$ and $h_{\mathrm{drift}}$ is a lightweight three-layer convolutional network with global average pooling acting on $D(x)$. Only these low-capacity heads are fitted on the training split. Constraining classifier capacity ensures that detection performance reflects the forensic information preserved in $p(x)$ and $D(x)$, which we verify through feature and stream ablations in Sections~\ref{sec:experiments} and~\ref{sec:diagnostics}.

\noindent\textbf{Fixed log-odds fusion.} Given stream scores in $(0, 1)$, we compute the combined detection score through fixed log-odds addition
\begin{equation}
\begin{aligned}
\ell(p)&:=\log\frac{p}{1-p},\qquad\sigma(v):=(1+e^{-v})^{-1},\\
    s(x)=s_{\mathrm{dual}}(x)&:=\sigma\big(\ell(s_{\mathrm{drift}})+\ell(s_{\mathrm{pos}})\big).
\end{aligned}
\label{eq:log_odds_fusion}
\end{equation}
This fusion rule introduces no learned combination weights or source-specific gating module. A stream score near $0.5$ contributes a near-zero log-odds term, whereas a confident prediction near $0$ or $1$ contributes a large signed log-odds term. Under calibrated stream posteriors, a uniform class prior, and conditional independence of the two readouts given the class label, summing the log-odds corresponds to adding the stream log-likelihood ratios. Because both readouts are extracted from the same probe trajectory, we treat this property as an analytical interpretation of the fixed rule rather than a strict independence assumption. Although a miscalibrated high-confidence error from one stream can still oppose correct evidence from the other head, our empirical evaluations in Sections~\ref{subsec:main_results} and~\ref{subsec:efficiency_length} show that fixed log-odds addition substantially improves aggregate detection and low-FPR sensitivity and matches or exceeds the best post-hoc static linear weighting across inversion horizons.

\noindent\textbf{Shared probe execution.} Both streams reuse the cached trajectories and endpoints from the same first inversion, denoising pass, and second inversion defined in Section~\ref{subsec:shared_probe}. Once these probe responses are cached, joint scoring requires no additional diffusion-model passes, leaving only lightweight feature construction and head evaluation whose runtime costs are quantified in Section~\ref{subsec:efficiency_length}.

%% file: figures/fig_posture_architecture.tex
\begin{figure*}[!t]
    \centering
    \includegraphics[width=\textwidth]{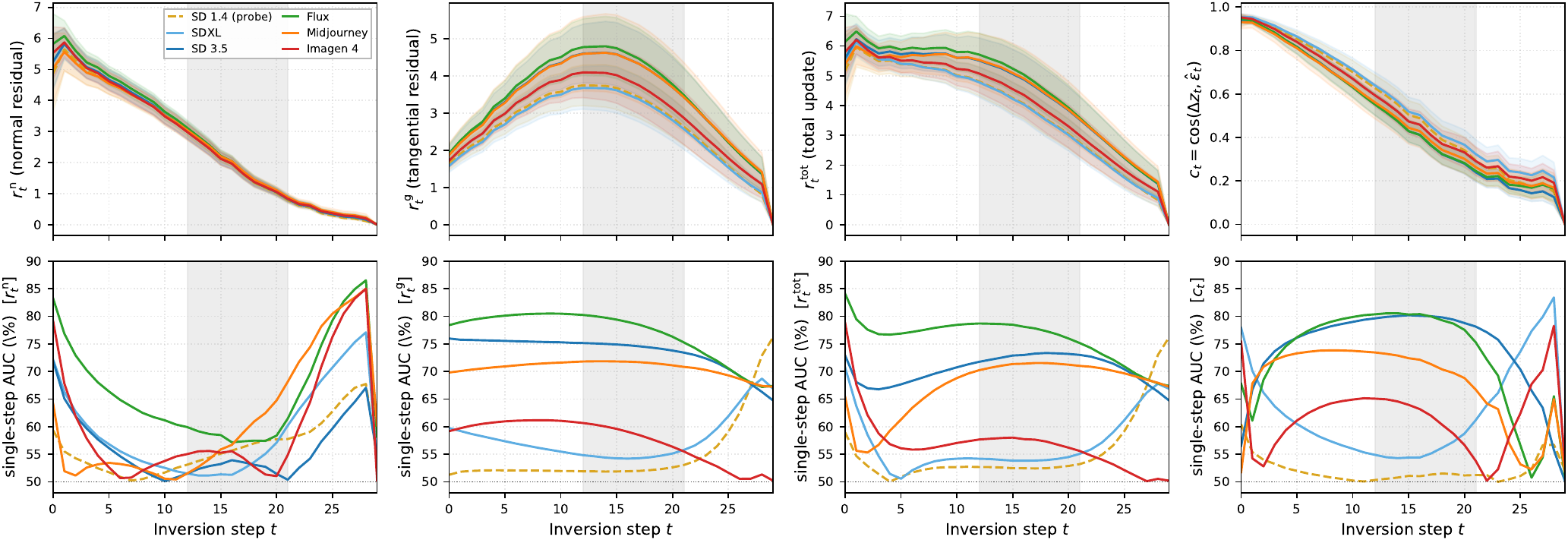}
    \caption{\textbf{Step-wise directional diagnostics.} The top row shows mean trajectories and shaded variability bands across inversion steps for the aligned update magnitude, orthogonal update magnitude, total update magnitude, and diagnostic update-noise cosine. The bottom row reports the corresponding single-step detection AUC at each inversion step. The upper-right panel plots the signed update-noise cosine $c_t^{\mathrm{diag}}$ (labeled $c_t$ on the vertical axis), whereas Eq.~\eqref{eq:stabilized_scalars} uses the nonnegative aligned fraction $\hat{\tilde{c}}_t$ and Eq.~\eqref{eq:affine_update} denotes the DDIM schedule coefficient by $c_t$.}
    \label{fig:posture_dynamics}
\end{figure*}

%% file: sections/sec5_experiments.tex
\section{Experimental Evaluation}\label{sec:experiments}

We conduct extensive experiments to evaluate \textsc{Manifold Signatures} and the probe-relative analytical framework developed in Section~\ref{sec:theory}. In this section, we assess cross-generator and cross-dataset generalization, high-specificity detection in the low false-positive rate (FPR) regime, robustness under lossy JPEG compression, and computational efficiency across inversion horizons $T \in \{15, 30, 50\}$. Section~\ref{sec:diagnostics} then examines the probe-predicted reference direction, temporal windows, intermediate drift snapshots, and cross-architecture probe configurations.

\subsection{Experimental Setup and Evaluation Protocols}\label{subsec:exp_setup}

\noindent\textbf{Training Data and Strict-Crop Policy.} The posture and drift heads share a training and validation pool of 50,000 images comprising 25,000 real images from ImageNet~\cite{deng2009imagenet} and 25,000 synthetic images drawn from Stable Diffusion v1.4 (15,000), Stable Diffusion v3.5 (5,000), and Flux.1 (5,000). All images are converted to RGB PNG and partitioned using a 40,000/10,000 train/validation split stratified by class label with a fixed random seed of 42. Across all training, validation, and test sets, we enforce a uniform strict-crop policy by retaining only images whose shorter side is at least 512 pixels and center-cropping them to $512 \times 512$ without upscaling, while discarding smaller images. All baseline detectors are evaluated under the identical strict-crop policy on the exact same real-image pools to ensure pixel-equivalent comparison.

\noindent\textbf{Held-Out Benchmark and 12-Source Diagnostic Suite.} Our primary benchmark excludes all generators present in the training mixture (SD~1.4, SD~3.5, and Flux.1) to focus strictly on unseen generator and cross-dataset transfer. It consists of Chameleon~\cite{yan2025sanity} and eight held-out generators comprising three open-weight models (SD~1.5 and Wukong from GenImage~\cite{zhu2023genimage}, together with SDXL) and four commercial systems (DALL-E~3, Imagen~4,  Midjourney~v7, and GPT-Image~1.5) from OpenFake~\cite{livernoche2025openfake}, each evaluated on 500 real and 500 synthetic images. Chameleon~\cite{yan2025sanity} provides a realistic cross-dataset shift in which both real and synthetic distributions depart from the ImageNet-plus-generator training setup, evaluated zero-shot on the same balanced 1,000-image stratified subset (500 real and 500 fake, fixed seed 42) without fine-tuning. For completeness and stream-level ablation, our full 12-source diagnostic suite additionally includes held-out test splits of SD~1.4 (testing the near-probe regime), SD~3.5, and Flux.1, which are excluded from the main nine-source held-out aggregate.

\noindent\textbf{Diagnostic Protocols.} While Tables~\ref{tab:main_heldout}--\ref{tab:jpeg_robustness} evaluate the main posture and drift heads fitted on the full 50K-image training and validation pool, our sensitivity and mechanism studies in Tables~\ref{tab:trajectory_length}--\ref{tab:probe_family} employ controlled diagnostic sub-protocols to keep multi-horizon re-extraction and dense window sweeps computationally tractable and to isolate raw feature separability from classifier complexity. The inversion-length sweep (Table~\ref{tab:trajectory_length}), the random-direction control (Table~\ref{tab:posture_diagnostics}), and the snapshot placement ablation (Table~\ref{tab:snapshot}) refit the respective scoring heads on stratified 25K-image diagnostic subsets. To evaluate raw step-wise posture separability without engineered summaries or endpoint scalars, the temporal-window study (Table~\ref{tab:step_window}) fits $L_2$-regularized logistic regression on raw per-step posture features from 20K images sampled from the multi-generator training split, and the cross-architecture probe study (Table~\ref{tab:probe_family}) applies the same logistic regression procedure to a matched 20K single-source split of 10K real ImageNet images and 10K SD~1.4 synthetic images. Every comparison within a given diagnostic table therefore shares an identical training split and classifier protocol.

\noindent\textbf{Baseline Reproduction.} We compare against nine state-of-the-art detectors using public checkpoints and author-released inference pipelines wrapped for uniform I/O and strict-crop preprocessing, including CNNDetection~\cite{wang2020cnn} (ProGAN-trained ResNet-50), UniversalFakeDetect (UFD)~\cite{ojha2023towards} (CLIP features with a linear classifier), DRCT~\cite{chen2024drct} (contrastive diffusion-reconstruction detector), DIRE~\cite{wang2023dire}, AEROBLADE~\cite{ricker2024aeroblade}, $\text{LaRE}^2$~\cite{luo2024lare2}, AIDE-SD~1.4~\cite{yan2025sanity}, DTAD~\cite{liang2025denoising}, and MIBD~\cite{brokman2025manifold}. For MIBD, we apply our $512 \times 512$ strict-crop wrapper prior to its internal preprocessing to prevent aspect-ratio failures on non-square inputs, yielding 61.7\% mean AUC and 80.6\% AUC on Chameleon.

\noindent\textbf{Metrics and Statistical Testing.} We report area under the ROC curve (AUC, \%) and true positive rate at a 1\% false positive rate ($\mathrm{TPR}@1\%\mathrm{FPR}$, \%), with aggregate metrics computed as the macro-average across evaluation columns. Confidence intervals (CIs) are estimated via stratified bootstrap with $B = 1000$ resamples by sampling real and synthetic instances with replacement independently within each column, and paired comparisons use shared bootstrap resampling indices on the identical image sets.

\input{tables/section5/main_heldout}

\subsection{Cross-Generator and Cross-Dataset Generalization}\label{subsec:main_results}
Table~\ref{tab:main_heldout} reports detection performance across Chameleon and the eight held-out generators. \textsc{Manifold Signatures} achieves 92.0\% mean AUC, surpassing DTAD (79.6\%), the strongest external baseline, by 12.4 percentage points. Our fused detector leads on five evaluation columns and ties DTAD on SD~1.5 at the displayed precision (99.9\%). Among individual columns where baselines lead, DTAD achieves higher AUC on SDXL (96.8\% versus 96.3\%) and Midjourney~v5 (96.9\% versus 92.2\%), while DRCT leads slightly on GPT-Image~1.5 (80.0\% versus 79.2\%). Section~\ref{subsec:multi_probe} examines how upgrading the frozen probe affects posture detection on Midjourney~v5 and Chameleon.

\input{tables/section5/full_12source}

To examine how the two individual streams contribute to these results, Table~\ref{tab:full_12source} reports per-source AUCs over the full 12-source diagnostic suite, including separate columns for the spatial drift stream (\emph{Drift}), the trajectory posture stream (\emph{Posture}), and their parameter-free log-odds fusion (\emph{Ours}). Across all 12 sources, the standalone drift and posture streams obtain mean AUCs of 91.3\% and 91.5\%, respectively, each surpassing all external baselines (led by DRCT at 79.2\% and DTAD at 79.1\%). Combining the two streams raises the 12-source mean AUC to 94.0\%. Table~\ref{tab:full_12source} also illustrates how the two streams complement each other across generator regimes. Trajectory posture outperforms spatial drift on architecturally mismatched generators such as DALL-E~3 (91.9\% versus 85.7\%), Midjourney~v5 (92.5\% versus 79.7\%), and Flux.1 (99.3\% versus 97.4\%), whereas spatial drift rescues detection on sources where global posture weakens, including GPT-Image~1.5 (81.8\% versus 69.2\%) and Midjourney~v7 (85.9\% versus 82.9\%), while maintaining 99.6\% to 99.9\% AUC on SD-lineage models.

\subsection[High-Specificity Forensic Regime (Low-FPR Analysis)]{High-Specificity Forensic Regime\\(Low-FPR Analysis)}\label{subsec:low_fpr}
To evaluate forensic reliability at a strict low false-alarm operating point, we measure TPR at 1\% FPR. On the nine-source held-out benchmark, the fused detector achieves 58.3\% mean TPR at 1\% FPR, outperforming DTAD (37.7\%), the strongest baseline in Table~\ref{tab:main_heldout}, by 20.6 percentage points. Table~\ref{tab:low_fpr_heldout} provides the source-level breakdown across detectors with available per-source low-FPR measurements, where our fused detector reaches 99.4\% on SD~1.5, 99.6\% on Wukong, and 79.6\% on both SDXL and Imagen~4, while AIDE-SD~1.4 leads on Midjourney~v7 (54.4\% versus 46.0\%).

\input{figures/fig_lowfpr_evaluation}

\input{tables/section5/low_fpr_heldout}

Figure~\ref{fig:low_fpr_roc} plots the ROC curves available over the 12-source suite on a logarithmic FPR axis. At 1\% FPR, the fused detector reaches 68.1\% mean TPR, more than doubling AIDE-SD~1.4 at 30.1\% and exceeding MIBD (11.1\%) and DRCT (10.8\%) by more than a factor of six.

\subsection{Robustness Under JPEG Compression}\label{subsec:jpeg_robustness}
Because images shared online routinely undergo lossy re-encoding, Table~\ref{tab:jpeg_robustness} evaluates \textsc{Manifold Signatures} and four representative baselines under single-pass JPEG compression at quality factors $Q \in \{75, 50\}$ across the 12-source suite.

\input{tables/section5/jpeg_robustness}

\textsc{Manifold Signatures} retains a mean AUC of 90.7\% at $Q = 75$ ($-3.3$ percentage points) and 87.4\% at $Q = 50$ ($-6.6$ percentage points). Under the same compression levels, DRCT drops by $8.0$ and $7.3$ percentage points, while AEROBLADE drops by $7.0$ and $13.6$ percentage points. AIDE-SD~1.4 exhibits an atypical increase under compression ($+6.7$ percentage points at $Q = 75$), reflecting strong JPEG augmentation during its training that penalizes clean PNG test inputs. Even at $Q = 50$, \textsc{Manifold Signatures} achieves the highest absolute AUC on 9 of the 12 evaluation sources and maintains a 6.0 percentage point lead in mean AUC over AIDE-SD~1.4 (87.4\% versus 81.4\%). Across individual columns, the largest compression-induced declines for \textsc{Manifold Signatures} occur on commercial sources with weaker clean separation, namely GPT-Image~1.5 and MJ-7, whereas on Chameleon, re-encoding at $Q = 50$ slightly increases AUC from 81.3\% to 82.4\% by harmonizing background compression differences across real and synthetic images.

\subsection[Inference Cost, Inversion Length, and Fusion Sensitivity]{Inference Cost, Inversion Length,\\and Fusion Sensitivity}\label{subsec:efficiency_length}

\input{tables/section5/inference_cost}

\noindent\textbf{Amortized Inference Cost.} Table~\ref{tab:inference_cost} reports the amortized per-image runtime and peak GPU memory of \textsc{Manifold Signatures} on an NVIDIA RTX 5090 GPU under the default $T = 30$ configuration. The primary computational cost comes from evaluating the frozen diffusion backbone along the DDIM inversion path ($\sim 0.05\text{ s}$ per image at batch size 32). Once the trajectory latents are cached during the inversion pass, computing and scoring the spatial drift signature requires only $\sim 0.007\text{ s}$ per image. Because posture and drift share the same probe trajectory, dual-stream fusion runs in $\sim 0.06\text{ s}$ per image without requiring an additional inversion pass.

\input{tables/section5/trajectory_length}

\noindent\textbf{Sensitivity to Inversion Length ($T \in \{15, 30, 50\}$).} To verify that our signatures do not depend on a single discretization grid, we re-extract full probe trajectories and refit both scoring heads from scratch for $T \in \{15, 30, 50\}$ under the controlled diagnostic sub-protocol across 11 generators. As shown in Table~\ref{tab:trajectory_length}, the fused detector remains highly stable across inversion horizons, achieving mean AUCs of 86.2\% ($T = 15$), 85.9\% ($T = 30$), and 86.1\% ($T = 50$). Increasing the horizon to $T = 50$ improves the standalone drift stream from 79.8\% to 82.0\% (with notable gains on SDXL, Imagen~4, MJ-5, and MJ-7), whereas the posture stream performs strongly even on the coarser $T = 15$ grid (85.3\%). From a deployment perspective, halving the inversion budget to $T = 15$ cuts inference latency by roughly 50\% (to $\sim 0.03\text{ s}$ per image) without degrading aggregate detection accuracy. On GPT-Image~1.5, the diagnostic heads refitted on the smaller 25K subset yield fused AUCs of 41.8\% to 43.6\% across the three horizons (43.0\% at $T = 30$), whereas the main detector fitted on the 40K training split of the 50K training and validation pool reaches 79.2\% at $T = 30$ (Table~\ref{tab:full_12source}). These results come from different fitting protocols; Section~\ref{subsec:window_ablation} separately examines the temporal distribution of posture evidence.

\noindent\textbf{Validation of Parameter-Free Log-Odds Fusion.} Using the multi-horizon runs in Table~\ref{tab:trajectory_length}, we also compare our parameter-free log-odds fusion rule in Eq.~\eqref{eq:log_odds_fusion} against a static linear combination $\alpha s_{\mathrm{drift}} + (1 - \alpha) s_{\mathrm{pos}}$ swept over $\alpha \in [0, 1]$ in increments of $0.05$, as well as a heuristic confidence-weighted average. Across individual generators at $T = 30$, the oracle best static weight $\alpha^*$ varies widely by source regime, as mismatched sources favor posture with small $\alpha^*$ (such as $\alpha^* = 0.10$ on SD~3.5 and MJ-7, $\alpha^* = 0.15$ on DALL-E~3, and $\alpha^* = 0.20$ on Flux.1 and MJ-5), whereas cognate or drift-dominated sources require much larger $\alpha^*$ (such as $\alpha^* = 0.45$ on SD~1.4 and Imagen~4, $\alpha^* = 0.60$ on SDXL, and $\alpha^* = 0.65$ on MJ-7 at $T = 50$). Even if one selects the single best global static weight $\alpha$ in hindsight on the test set, it yields mean AUCs of 86.17\% ($T = 15$, $\alpha = 0.35$), 85.59\% ($T = 30$, $\alpha = 0.30$), and 86.03\% ($T = 50$, $\alpha = 0.40$), while heuristic confidence weighting obtains 85.93\%, 85.53\%, and 86.06\%. Our parameter-free log-odds fusion achieves 86.25\% ($T = 15$), 85.85\% ($T = 30$), and 86.09\% ($T = 50$), matching or slightly exceeding the post-hoc static oracle within $0.06$ to $0.26$ percentage points across all three horizons without requiring a tuned fusion weight.

%% file: tables/section5/main_heldout.tex
\begin{table*}[!t]
\centering
\caption{\textbf{Cross-generator and cross-dataset comparison on the 9-source held-out benchmark.} Source columns report AUC (\%); the final column reports mean TPR (\%) at 1\% FPR. Generators present in the training mixture (SD~1.4, SD~3.5, and Flux.1) are excluded. Cham.\ denotes the balanced 1,000-image Chameleon subset~\cite{yan2025sanity}; Wuk.\ denotes Wukong; Imag.~4 denotes Imagen~4; MJ-5 and MJ-7 denote Midjourney v5 and v7; GPT-1.5 denotes GPT-Image~1.5. Best and second-best distinct values per column are in \textbf{bold} and \underline{underlined}, respectively; ties are marked at the displayed precision.}
\label{tab:main_heldout}
\small
\setlength{\tabcolsep}{3.2pt}
\begin{tabular}{@{}l c ccc ccccc cc@{}}
\toprule
& & \multicolumn{3}{c}{Open-Source / Open-Weight} & \multicolumn{5}{c}{Commercial Systems} & & \\
\cmidrule(lr){3-5}\cmidrule(lr){6-10}
Method & Cham. & SD\,1.5 & Wuk. & SDXL & DALL-E\,3 & Imag.\,4 & MJ-5 & MJ-7 & GPT-1.5 & \shortstack{Mean\\AUC} & \shortstack{Mean TPR\\@1\% FPR} \\
\midrule
UFD~\cite{ojha2023towards} & 41.1 & 65.4 & 38.6 & 71.8 & 25.4 & 23.1 & 32.9 & 48.2 & 35.5 & 42.5 & 1.4 \\
CNNDet~\cite{wang2020cnn} & 32.7 & 50.7 & 48.4 & 49.8 & 42.3 & 43.7 & 53.4 & 54.2 & 52.6 & 47.5 & 0.9 \\
DIRE~\cite{wang2023dire} & 64.5 & 58.2 & 59.4 & 53.7 & 58.6 & 62.4 & 61.1 & 56.1 & 59.0 & 59.2 & 0.0 \\
$\text{LaRE}^2$~\cite{luo2024lare2} & 50.5 & 71.6 & 64.3 & 66.9 & 54.2 & 63.9 & 72.6 & 55.9 & 58.8 & 62.1 & 0.6 \\
DRCT~\cite{chen2024drct} & 68.6 & 93.6 & 93.9 & 77.5 & \underline{78.1} & 68.6 & 80.5 & \underline{68.8} & \textbf{80.0} & 78.8 & 10.1 \\
AEROBLADE~\cite{ricker2024aeroblade} & 59.7 & 92.7 & 93.1 & 82.7 & 69.3 & 77.1 & \underline{96.5} & 66.1 & 47.5 & 76.1 & 3.2 \\
DTAD~\cite{liang2025denoising} & 67.1 & \textbf{99.9} & \underline{99.7} & \textbf{96.8} & 56.8 & \underline{89.7} & \textbf{96.9} & 62.4 & 46.9 & \underline{79.6} & \underline{37.7} \\
MIBD~\cite{brokman2025manifold} & \underline{80.6} & 45.9 & 46.7 & 74.0 & 75.7 & 84.9 & 40.4 & 54.5 & 52.7 & 61.7 & 8.7 \\
AIDE-SD\,1.4~\cite{yan2025sanity} & 71.6 & \underline{99.8} & 99.3 & 61.2 & 78.0 & 60.1 & 91.1 & 62.7 & 58.4 & 75.8 & 28.7 \\
\midrule
\textbf{\shortstack[l]{\textsc{Manifold Signatures}\\(Ours)}} & \textbf{81.3} & \textbf{99.9} & \textbf{99.9} & \underline{96.3} & \textbf{93.5} & \textbf{97.4} & 92.2 & \textbf{88.2} & \underline{79.2} & \textbf{92.0} & \textbf{58.3} \\
\bottomrule
\end{tabular}
\end{table*}

%% file: tables/section5/full_12source.tex
\begin{table*}[!t]
\centering
\caption{\textbf{Full 12-source evaluation and individual stream breakdown.} Source rows report AUC (\%). Unlike Table~\ref{tab:main_heldout}, this table includes held-out splits of the three training-mixture generators (SD~1.4, SD~3.5, and Flux.1). Spatial Drift and Trajectory Posture are reported alongside their log-odds fusion (\emph{Ours}). Best values across all displayed streams and detectors per row are in \textbf{bold}; best external baselines are \underline{underlined}. Ties are marked at the displayed precision. The last row reports mean TPR (\%) at 1\% FPR over all 12 sources; ``--'' denotes unavailable results. DTAD's available nine-source mean TPR is reported in Table~\ref{tab:main_heldout}.}
\label{tab:full_12source}
\small
\setlength{\tabcolsep}{4pt}
\begin{tabular}{@{}l ccc cccccc@{}}
\toprule
& \multicolumn{3}{c}{\textsc{Manifold Signatures}} & \multicolumn{6}{c}{Baseline Detectors} \\
\cmidrule(lr){2-4}\cmidrule(lr){5-10}
Source & Drift & Posture & \textbf{Ours (Fused)} & DRCT & AIDE-SD\,1.4 & MIBD & AEROBLADE & $\text{LaRE}^2$ & DTAD \\
\midrule
SD\,1.4 (diag.) & 99.9 & 99.4 & \textbf{100.0} & 93.1 & 99.8 & 47.3 & 92.3 & 64.2 & \underline{99.9} \\
SD\,1.5 & \textbf{99.9} & 98.9 & \textbf{99.9} & 93.6 & 99.8 & 45.9 & 92.7 & 71.6 & \textbf{\underline{99.9}} \\
Wukong & 99.6 & 99.4 & \textbf{99.9} & 93.9 & 99.3 & 46.7 & 93.1 & 64.3 & \underline{99.7} \\
SDXL & 94.6 & 94.1 & 96.3 & 77.5 & 61.2 & 74.0 & 82.7 & 66.9 & \textbf{\underline{96.8}} \\
SD\,3.5 (diag.) & 98.5 & 99.7 & \textbf{99.9} & 69.0 & 64.5 & 76.4 & \underline{76.9} & 67.0 & 65.4 \\
Flux.1 (diag.) & 97.4 & 99.3 & \textbf{99.6} & 78.8 & 80.1 & 81.8 & \underline{90.5} & 71.6 & 67.1 \\
DALL-E\,3 & 85.7 & 91.9 & \textbf{93.5} & \underline{78.1} & 78.0 & 75.7 & 69.3 & 54.2 & 56.8 \\
Imagen\,4 & 94.5 & 95.7 & \textbf{97.4} & 68.6 & 60.1 & 84.9 & 77.1 & 63.9 & \underline{89.7} \\
MJ-5 & 79.7 & 92.5 & 92.2 & 80.5 & 91.1 & 40.4 & 96.5 & 72.6 & \textbf{\underline{96.9}} \\
MJ-7 & 85.9 & 82.9 & \textbf{88.2} & \underline{68.8} & 62.7 & 54.5 & 66.1 & 55.9 & 62.4 \\
GPT-Image\,1.5 & \textbf{81.8} & 69.2 & 79.2 & \underline{80.0} & 58.4 & 52.7 & 47.5 & 58.8 & 46.9 \\
Chameleon & 77.2 & 76.2 & \textbf{81.3} & 68.6 & 71.6 & \underline{80.6} & 59.7 & 50.5 & 67.1 \\
\midrule
Mean AUC (12-src) & 91.3 & 91.5 & \textbf{94.0} & \underline{79.2} & 77.2 & 63.4 & 78.7 & 63.5 & 79.1 \\
Mean TPR@1\% FPR (12-src) & -- & -- & \textbf{68.1} & 10.8 & \underline{30.1} & 11.1 & 2.9 & 0.6 & -- \\
\bottomrule
\end{tabular}
\end{table*}

%% file: figures/fig_lowfpr_evaluation.tex
\begin{figure}[!t]
    \centering
    \includegraphics[width=\columnwidth]{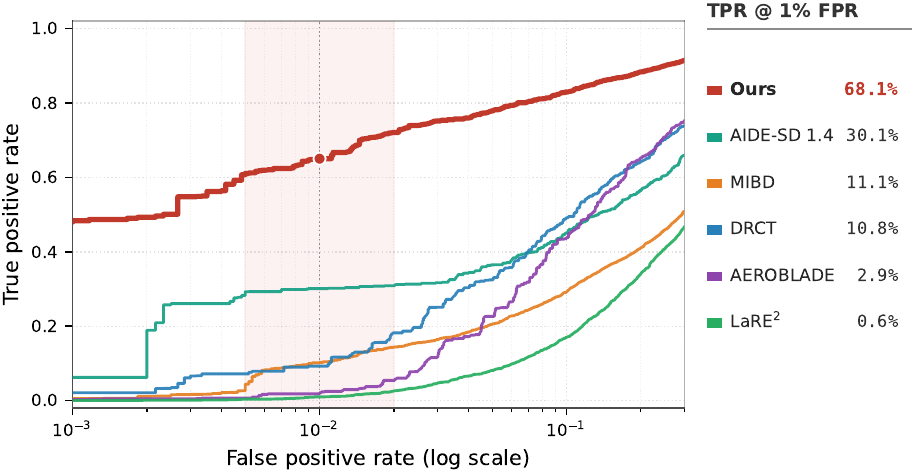}
    \caption{\textbf{Available ROC curves in the low-FPR regime across the 12-source suite.} The horizontal axis uses a logarithmic scale, and the shaded region marks $\mathrm{FPR} \in [0.5\%, 5\%]$. The legend lists the mean TPR at 1\% FPR for each plotted detector. DTAD's 12-source curve is unavailable.}
    \label{fig:low_fpr_roc}
\end{figure}

%% file: tables/section5/low_fpr_heldout.tex
\begin{table*}[!t]
\centering
\caption{\textbf{Source-wise low-FPR performance of selected detectors on the 9-source held-out benchmark.} Entries are TPR (\%) measured at 1\% FPR; training-mixture generators are excluded. This table includes detectors with available per-source measurements, while DTAD's available nine-source mean is reported in Table~\ref{tab:main_heldout}. Best and second-best values per column are in \textbf{bold} and \underline{underlined}, respectively, among the methods shown here.}
\label{tab:low_fpr_heldout}
\small
\setlength{\tabcolsep}{3.2pt}
\begin{tabular}{@{}l ccc ccccc c c@{}}
\toprule
& \multicolumn{3}{c}{Open-Source / Open-Weight} & \multicolumn{5}{c}{Commercial Systems} & & \\
\cmidrule(lr){2-4}\cmidrule(lr){5-9}
Method & SD\,1.5 & Wuk. & SDXL & DALL-E\,3 & Imag.\,4 & MJ-5 & MJ-7 & GPT-1.5 & Cham. & \shortstack{Mean TPR\\@1\% FPR} \\
\midrule
DRCT~\cite{chen2024drct} & 28.4 & 27.4 & 3.8 & 5.6 & 1.8 & 3.6 & \underline{6.2} & \underline{7.6} & 6.4 & 10.1 \\
AEROBLADE~\cite{ricker2024aeroblade} & 2.2 & 0.8 & 0.2 & 0.0 & 0.6 & \underline{24.2} & 0.6 & 0.4 & 0.2 & 3.2 \\
MIBD~\cite{brokman2025manifold} & 1.0 & 1.8 & \underline{15.6} & \underline{7.8} & \underline{31.0} & 2.4 & 4.0 & 3.0 & \underline{11.8} & 8.7 \\
AIDE-SD\,1.4~\cite{yan2025sanity} & \underline{98.6} & \underline{91.4} & 0.6 & 5.8 & 0.0 & 1.0 & \textbf{54.4} & 1.4 & 5.2 & \underline{28.7} \\
\midrule
\textbf{\shortstack[l]{\textsc{Manifold Signatures}\\(Ours)}} & \textbf{99.4} & \textbf{99.6} & \textbf{79.6} & \textbf{57.0} & \textbf{79.6} & \textbf{34.3} & \underline{46.0} & \textbf{12.2} & \textbf{17.2} & \textbf{58.3} \\
\bottomrule
\end{tabular}
\end{table*}

%% file: tables/section5/jpeg_robustness.tex
\begin{table*}[!t]
\centering
\caption{\textbf{JPEG-compression robustness across the 12-source suite (AUC, \%).} Each detector is evaluated on clean inputs and after single-pass JPEG re-encoding at $Q \in \{75, 50\}$. The bottom rows report means over the displayed source AUCs and changes relative to the displayed clean means. \textbf{Bold} and \underline{underline} mark the two best distinct values across detectors for each row and compression level.}
\label{tab:jpeg_robustness}
\footnotesize
\setlength{\tabcolsep}{2pt}
\begin{tabular*}{\textwidth}{@{\extracolsep{\fill}}l ccc ccc ccc ccc ccc@{}}
\toprule
& \multicolumn{3}{c}{\textbf{\shortstack{\textsc{Manifold Signatures}\\(Ours)}}} & \multicolumn{3}{c}{DRCT~\cite{chen2024drct}} & \multicolumn{3}{c}{AIDE-SD\,1.4~\cite{yan2025sanity}} & \multicolumn{3}{c}{MIBD~\cite{brokman2025manifold}} & \multicolumn{3}{c}{AEROBLADE~\cite{ricker2024aeroblade}} \\
\cmidrule(lr){2-4}\cmidrule(lr){5-7}\cmidrule(lr){8-10}\cmidrule(lr){11-13}\cmidrule(lr){14-16}
Source & Clean & $Q=75$ & $Q=50$ & Clean & $Q=75$ & $Q=50$ & Clean & $Q=75$ & $Q=50$ & Clean & $Q=75$ & $Q=50$ & Clean & $Q=75$ & $Q=50$ \\
\midrule
SD\,1.4 & \textbf{100.0} & \textbf{99.2} & \textbf{95.6} & 93.1 & 78.0 & 72.6 & \underline{99.8} & \underline{94.3} & \underline{92.6} & 47.3 & 50.5 & 48.7 & 92.3 & 74.0 & 63.8 \\
SD\,1.5 & \textbf{99.9} & \textbf{98.9} & \textbf{95.6} & 93.6 & 78.7 & 74.1 & \underline{99.8} & \underline{94.2} & \underline{92.9} & 45.9 & 49.2 & 47.2 & 92.7 & 75.1 & 65.9 \\
Wukong & \textbf{99.9} & \textbf{99.1} & \textbf{96.8} & 93.9 & 72.5 & 71.4 & \underline{99.3} & \underline{89.8} & \underline{88.6} & 46.7 & 49.6 & 48.1 & 93.1 & 75.5 & 66.4 \\
SDXL & \textbf{96.3} & \textbf{92.2} & \textbf{86.8} & 77.5 & 73.0 & 72.9 & 61.2 & \underline{85.9} & \underline{83.3} & 74.0 & 75.4 & 74.2 & \underline{82.7} & 79.4 & 76.9 \\
SD\,3.5 & \textbf{99.9} & \textbf{98.2} & \textbf{95.2} & 69.0 & 68.2 & 66.2 & 64.5 & \underline{84.0} & \underline{79.6} & 76.4 & 76.9 & 75.5 & \underline{76.9} & 72.9 & 69.8 \\
Flux.1 & \textbf{99.6} & \textbf{99.3} & \textbf{98.2} & 78.8 & 72.7 & 74.3 & 80.1 & \underline{90.1} & 83.6 & 81.8 & 80.6 & 79.5 & \underline{90.5} & 89.0 & \underline{84.2} \\
DALL-E\,3 & \textbf{93.5} & \textbf{92.7} & \textbf{87.3} & \underline{78.1} & 61.1 & \underline{82.2} & 78.0 & \underline{82.2} & 68.9 & 75.7 & 72.4 & 72.9 & 69.3 & 65.9 & 42.1 \\
Imagen\,4 & \textbf{97.4} & \textbf{94.4} & \textbf{92.9} & 68.6 & 64.1 & 67.5 & 60.1 & 80.5 & 81.9 & \underline{84.9} & \underline{85.2} & \underline{83.3} & 77.1 & 72.8 & 70.5 \\
MJ-5 & \underline{92.2} & \underline{85.9} & 80.6 & 80.5 & 69.5 & 70.4 & 91.1 & 84.2 & \underline{82.6} & 40.4 & 43.1 & 40.7 & \textbf{96.5} & \textbf{89.7} & \textbf{84.6} \\
MJ-7 & \textbf{88.2} & \underline{80.0} & \underline{72.8} & \underline{68.8} & 69.1 & 65.6 & 62.7 & \textbf{84.9} & \textbf{82.0} & 54.5 & 58.6 & 54.2 & 66.1 & 61.3 & 57.9 \\
GPT-1.5 & \underline{79.2} & \underline{72.4} & 64.2 & \textbf{80.0} & \textbf{75.5} & \textbf{76.1} & 58.4 & 68.9 & \underline{69.5} & 52.7 & 53.4 & 50.1 & 47.5 & 42.8 & 39.6 \\
Chameleon & \textbf{81.3} & \underline{75.5} & \textbf{82.4} & 68.6 & 71.8 & 69.9 & 71.6 & 67.3 & 70.7 & \underline{80.6} & \textbf{84.5} & \underline{79.6} & 59.7 & 62.5 & 59.0 \\
\midrule
Mean AUC & \textbf{94.0} & \textbf{90.7} & \textbf{87.4} & \underline{79.2} & 71.2 & 71.9 & 77.2 & \underline{83.9} & \underline{81.4} & 63.4 & 65.0 & 62.8 & 78.7 & 71.7 & 65.1 \\
$\Delta$AUC vs.\ Clean & -- & $-3.3$ & $-6.6$ & -- & $-8.0$ & $-7.3$ & -- & $+6.7$ & $+4.2$ & -- & $+1.6$ & $-0.6$ & -- & $-7.0$ & $-13.6$ \\
\bottomrule
\end{tabular*}
\end{table*}

%% file: tables/section5/inference_cost.tex
\begin{table}[!t]
\centering
\caption{\textbf{Amortized per-image inference cost of \textsc{Manifold Signatures}} on a single NVIDIA RTX 5090 (32GB) GPU ($512 \times 512$ inputs, fp16, batch size 32, $T = 30$ deterministic DDIM inversion steps). Median over 1,000 images after warm-up.}
\label{tab:inference_cost}
\footnotesize
\begin{tabular*}{\linewidth}{@{}p{0.49\linewidth}@{\extracolsep{\fill}}cc@{}}
\toprule
Configuration & \shortstack{Time\\(s / image)} & \shortstack{Peak GPU Mem.\\(GB)} \\
\midrule
Drift score from cached probe response & $\sim 0.007$ & $\sim 3.6$ \\
Posture score from probe response & $\sim 0.050$ & $\sim 30.9$ \\
Dual fusion (shared inversion pass) & $\sim 0.060$ & $\sim 30.9$ \\
\bottomrule
\end{tabular*}
\end{table}

%% file: tables/section5/trajectory_length.tex
\begin{table*}[!t]
\centering
\caption{\textbf{Sensitivity to inversion trajectory length $T \in \{15, 30, 50\}$ (AUC, \%).} Each horizon uses freshly extracted trajectories and drift and posture heads refitted on the inversion-length diagnostic subset. Results compare the three horizons across 11 generators.}
\label{tab:trajectory_length}
\small
\setlength{\tabcolsep}{5.5pt}
\begin{tabular*}{\textwidth}{@{\extracolsep{\fill}}l ccc ccc ccc@{}}
\toprule
& \multicolumn{3}{c}{$T = 15$ Steps} & \multicolumn{3}{c}{$T = 30$ Steps (Default)} & \multicolumn{3}{c}{$T = 50$ Steps} \\
\cmidrule(lr){2-4}\cmidrule(lr){5-7}\cmidrule(lr){8-10}
Source & Drift & Posture & \textbf{Fused} & Drift & Posture & \textbf{Fused} & Drift & Posture & \textbf{Fused} \\
\midrule
SD\,1.4 (diag.) & 96.6 & 95.4 & 98.4 & 95.3 & 98.1 & \textbf{98.9} & 95.0 & 98.8 & \textbf{98.9} \\
SD\,3.5 (diag.) & 88.0 & 92.5 & \textbf{94.4} & 83.8 & 93.3 & 93.6 & 86.9 & 92.5 & 93.1 \\
Flux.1 (diag.) & 89.8 & 93.0 & 94.9 & 87.3 & 94.5 & 95.2 & 90.7 & 94.6 & \textbf{95.5} \\
SD\,1.5 & 94.4 & 94.6 & 97.2 & 93.1 & 97.6 & \textbf{98.3} & 92.9 & 98.2 & 98.2 \\
Wukong & 95.0 & 95.3 & 97.7 & 93.5 & 97.9 & 98.5 & 93.3 & 98.6 & \textbf{98.7} \\
SDXL & 78.5 & 87.0 & \textbf{87.2} & 79.5 & 77.1 & 81.0 & 83.4 & 80.1 & 85.2 \\
DALL-E\,3 & 75.1 & 87.4 & 86.9 & 77.8 & 87.9 & \textbf{88.4} & 73.7 & 86.8 & 85.3 \\
Imagen\,4 & 78.3 & 87.1 & 87.4 & 81.3 & 85.7 & 87.7 & 84.8 & 86.5 & \textbf{89.0} \\
MJ-5 & 70.8 & 88.1 & \textbf{86.7} & 74.8 & 85.0 & 86.1 & 80.2 & 84.8 & \textbf{86.7} \\
MJ-7 & 69.6 & 73.2 & 74.5 & 67.7 & 72.7 & 73.6 & 73.7 & 69.7 & \textbf{74.6} \\
GPT-Image\,1.5 & 44.7 & 44.4 & \textbf{43.6} & 44.1 & 44.4 & 43.0 & 47.5 & 39.4 & 41.8 \\
\midrule
Mean AUC (11-src) & 80.1 & 85.3 & \textbf{86.2} & 79.8 & 84.9 & 85.9 & 82.0 & 84.5 & 86.1 \\
\bottomrule
\end{tabular*}
\end{table*}

%% file: sections/sec6_diagnostics.tex
\section{Diagnostic and Sensitivity Analyses}\label{sec:diagnostics}

Beyond aggregate benchmark accuracy, we conduct controlled diagnostic experiments to test the three empirical questions formulated in Section~\ref{subsec:local_geometry} regarding the probe-defined reference axis (P1), the temporal distribution of directional evidence across source regimes (P2), and the spatial complementarity of multi-stage drift snapshots (P3), followed by a cross-architecture comparison of frozen diffusion probes.

\subsection{Probe Direction and Algebraic Audit (P1)}\label{subsec:coord_audit}

\input{tables/section6/posture_diagnostics}

To evaluate P1, we replace the probe-predicted reference axis $\hat{\epsilon}_t$ with random unit directions along the exact same cached latent trajectories while keeping the trajectory length, feature construction, and classifier protocol fixed. Projecting updates onto the probe-defined axis improves posture detection AUC across all 11 tested generators, yielding gains of $+2.5$ to $+9.4$ percentage points over random projections (Table~\ref{tab:posture_diagnostics}). To verify the single-step algebraic identities in Proposition~\ref{prop:exact_identities}, we also perform a double-precision cache audit across 1,000 trajectories by recovering $e_t = (z_{t+1} - s_t z_t) / c_t$ at the cached active transitions $k=2,\ldots,29$ where $c_t > 0$ (the first transition is excluded because its pre-update state is not retained in this cache). Comparing the directly measured orthogonal update norm $\|\Delta z_t^\perp\|$ against the closed-form state projection $(1 - s_t)\|P_{u_t}^\perp(z_t)\|$ yields a median relative discrepancy of $4.6 \times 10^{-16}$, confirming exact numerical self-consistency down to floating-point machine precision.

\subsection{Timing of Posture Evidence Across Regimes (P2)}\label{subsec:window_ablation}

\input{tables/section6/step_window}

\input{figures/fig_step_window}

Addressing P2, the last column of Table~\ref{tab:posture_diagnostics} reveals a structured regime split in the full-path orthogonal-magnitude ratio $\bar{r}^g$. All four SD-lineage UNet generators (SD~1.4, SD~1.5, Wukong, and SDXL) shift in the negative direction relative to real images ($d \in [-0.455, -0.150]$), indicating trajectories that remain slightly more aligned with the SD~1.4 probe axis on average, whereas architecturally distinct DiT and commercial generators (SD~3.5, Flux.1, DALL-E~3, Imagen~4, Midjourney-5, and GPT-Image~1.5) shift in the positive direction ($d \in [+0.165, +0.935]$) due to stronger transverse side-motion (with Midjourney-7 near zero at $d = -0.019$).

To locate where along the trajectory this separation emerges, we fit a separate $L_2$-regularized logistic regression classifier to raw per-step posture features across each prefix and disjoint window of the 29 active inversion transitions in the fixed 30-step schedule (Table~\ref{tab:step_window} and Fig.~\ref{fig:step_window}). Architecturally mismatched generators concentrate their discriminative posture signal in the early inversion steps. Using steps $1\text{--}10$ alone yields 92.6\% AUC on Imagen~4, 89.6\% on SDXL, and 82.2\% on DALL-E~3, compared with 74.1\%, 78.4\%, and 75.3\% when restricted to the late window (steps $21\text{--}29$). Probe-cognate sources such as SD~1.5 and Wukong exhibit the opposite temporal profile, rising from 74.1\% and 77.1\% in the early window to 91.9\% and 94.0\% in the late window, and reaching 94.5\% and 95.0\% across the full $1\text{--}29$ trajectory. This temporal divergence confirms the value of retaining posture measurements across the full inversion horizon rather than collapsing the path into a single global ratio.

For GPT-Image~1.5, raw linear-probe prefix AUC declines from 44.8\% at six steps to 33.4\% at 29 steps (Table~\ref{tab:step_window}). Because higher scores denote synthetic origin across all evaluation columns, an AUC below 50\% indicates that this diagnostic linear classifier ranks synthetic images from GPT-Image~1.5 below real ones more often than above. This inversion arises because the linear weights in late steps are dominated by SD-lineage training examples whose posture shifts have the opposite sign ($d < 0$ versus $d = +0.165$ in Table~\ref{tab:posture_diagnostics}), whereas our full nonlinear posture head $h_{\mathrm{pos}}$ and the spatial drift stream $h_{\mathrm{drift}}$ raise detection on GPT-Image~1.5 to 69.2\% and 81.8\% (79.2\% fused) under the main protocol (Table~\ref{tab:full_12source}).

\subsection{Intermediate Drift Snapshots (P3)}\label{subsec:snapshot_ablation}

\input{tables/section6/snapshot}

Evaluating P3, we test whether intermediate stage-wise displacement maps contribute discriminative spatial information beyond terminal round-trip residuals under the 25K-image diagnostic protocol (Table~\ref{tab:snapshot}). Using round-trip endpoint residuals alone ($\mathcal{T}_{\mathrm{snap}} = \emptyset$, 8 channels) achieves a mean AUC of 73.1\% across the nine held-out evaluation columns and 79.8\% across the five representative columns shown in Table~\ref{tab:snapshot}. Adding a single mid-inversion snapshot ($\{15\}$, 12 channels) raises the nine-source mean to 77.0\%, and incorporating three intermediate snapshots (20 channels) reaches 78.0\% under the default placement $\{6, 15, 24\}$. Across the three tested 20-channel configurations (default $\{6, 15, 24\}$, wide $\{3, 15, 27\}$, and mid-dense $\{10, 15, 20\}$), nine-source mean AUC remains stable between 78.0\% and 78.4\% (and between 86.4\% and 86.9\% on the five-source subset), confirming that multi-stage spatial displacements consistently improve upon endpoint-only comparisons (while the main drift head fitted on the 40K training split of the 50K training and validation pool averages 88.8\% across the nine held-out sources in Table~\ref{tab:full_12source}).

\subsection{Probe Choice Across Architectures}\label{subsec:multi_probe}

\input{tables/section6/probe_family}

To examine how the choice of frozen probe architecture affects posture detection, we compare the UNet-based SD~1.4 probe against the Diffusion Transformer probe PixArt-$\Sigma$~\cite{chen2024pixartsigma} using matched evaluation images and the same linear logistic regression procedure trained on 10K real ImageNet images and 10K SD~1.4 synthetic images (Table~\ref{tab:probe_family}). Because this single-source training split contains only SD~1.4 synthetic images, whose orthogonal posture ratio shifts negatively relative to real images ($d = -0.150$ in Table~\ref{tab:posture_diagnostics}), the linear classifier fitted to SD~1.4 features reverses score ranking when evaluated on positively shifted Midjourney~v5 ($d = +0.790$), producing an AUC of 32.9\% (which corresponds to 67.1\% AUC if the SD~1.4 scores are negated). Replacing the frozen SD~1.4 UNet and VAE with PixArt-$\Sigma$ eliminates this cross-family polarity reversal and lifts posture AUC from 32.9\% to 65.7\% on Midjourney~v5 and from 66.8\% to 79.9\% on the cross-dataset Chameleon benchmark, while SD~1.4 retains a natural advantage on the three SD-derived columns (97.1\% to 98.1\% versus 92.0\% to 93.7\%). These results confirm that trajectory posture is not tied to a single UNet parameterization and transfers effectively to transformer-based diffusion probes.

%% file: tables/section6/posture_diagnostics.tex
\begin{table}[!t]
\centering
\caption{\textbf{Posture AUC (\%) with predicted and random directions.} $\Delta$ is in percentage points. Cohen's $d$ measures the synthetic-minus-real shift in the full-path orthogonal-magnitude ratio $\bar{r}^g$. Diagnostic sources belong to training-generator families.}
\label{tab:posture_diagnostics}
\footnotesize
\setlength{\tabcolsep}{3pt}
\begin{tabular*}{\linewidth}{@{\extracolsep{\fill}}lrrrr@{}}
\toprule
Generator & Probe & Random & $\Delta$ & $d$ \\
\midrule
SD\,1.4 (diag.) & \textbf{97.3} & 87.9 & $+9.4$ & $-0.150$ \\
SD\,1.5 & \textbf{96.6} & 88.9 & $+7.7$ & $-0.210$ \\
Wukong & \textbf{97.5} & 90.3 & $+7.2$ & $-0.169$ \\
SDXL & \textbf{91.9} & 83.3 & $+8.5$ & $-0.455$ \\
SD\,3.5 (diag.) & \textbf{97.0} & 89.6 & $+7.3$ & $+0.935$ \\
Flux.1 (diag.) & \textbf{95.3} & 89.7 & $+5.6$ & $+0.866$ \\
DALL-E\,3 & \textbf{86.8} & 82.8 & $+4.0$ & $+0.507$ \\
Imagen\,4 & \textbf{93.8} & 88.1 & $+5.8$ & $+0.182$ \\
Midjourney-5 & \textbf{86.3} & 81.9 & $+4.4$ & $+0.790$ \\
Midjourney-7 & \textbf{80.1} & 72.9 & $+7.2$ & $-0.019$ \\
GPT-Image\,1.5 & \textbf{65.4} & 62.9 & $+2.5$ & $+0.165$ \\
\bottomrule
\end{tabular*}
\end{table}

%% file: tables/section6/step_window.tex
\begin{table*}[!t]
\centering
\caption{\textbf{Posture AUC (\%) by inversion prefix and window.} Logistic regression on raw per-step posture features $(r_t^n, r_t^g, c_t^{\mathrm{diag}}, r_t^g / r_t^n)$ uses 20K images from the multi-generator training split and a fixed 30-step trajectory. Here $c_t^{\mathrm{diag}}$ is the cached signed update-noise cosine. The Mean column averages the eight held-out generators (excluding Chameleon).}
\label{tab:step_window}
\footnotesize
\setlength{\tabcolsep}{3.5pt}
\begin{tabular*}{\textwidth}{@{\extracolsep{\fill}}l cccccccc c c@{}}
\toprule
Steps Used & SD\,1.5 & Wukong & SDXL & DALL-E\,3 & Imagen\,4 & MJ-5 & MJ-7 & GPT-Image\,1.5 & Chameleon & Mean \\
\midrule
Prefix 1--3 & 68.6 & 72.4 & 81.7 & 75.8 & 89.7 & 79.4 & 67.2 & 42.4 & 64.1 & 72.2 \\
Prefix 1--6 & 69.5 & 73.5 & 82.3 & 77.0 & \textbf{89.9} & 77.3 & 67.6 & \textbf{44.8} & 67.1 & 72.7 \\
Prefix 1--10 & 74.1 & 77.1 & 89.6 & \textbf{82.2} & \textbf{92.6} & 80.3 & 71.9 & 42.7 & 73.8 & 76.3 \\
Prefix 1--15 & 76.6 & 78.8 & 93.9 & 77.8 & 90.2 & 78.0 & \textbf{73.0} & 39.5 & 75.0 & 76.0 \\
Prefix 1--20 & 76.4 & 79.2 & \textbf{94.4} & 80.0 & 89.4 & 78.2 & 72.9 & 39.3 & \textbf{76.5} & 76.2 \\
Prefix 1--25 & 80.9 & 84.4 & 94.0 & 79.9 & 87.4 & 81.1 & 71.1 & 35.0 & 76.2 & 76.7 \\
Full 1--29 & \textbf{94.5} & \textbf{95.0} & 90.3 & 80.2 & 86.9 & \textbf{81.5} & 67.0 & 33.4 & 74.0 & \textbf{78.6} \\
\midrule
Window 1--10 only (Early) & 74.1 & 77.1 & 89.6 & \textbf{82.2} & \textbf{92.6} & 80.3 & 71.9 & 42.7 & 73.8 & 76.3 \\
Window 11--20 only (Mid) & 61.4 & 69.1 & 72.7 & 68.2 & 70.6 & 61.0 & 62.5 & \textbf{50.2} & 67.3 & 64.5 \\
Window 21--29 only (Late) & 91.9 & 94.0 & 78.4 & 75.3 & 74.1 & 73.9 & 58.5 & 39.3 & 70.7 & 73.2 \\
\bottomrule
\end{tabular*}
\end{table*}

%% file: figures/fig_step_window.tex
\begin{figure}[!t]
    \centering
    \includegraphics[width=\columnwidth]{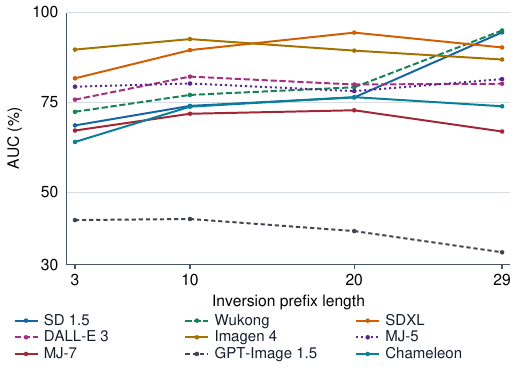}
    \caption{\textbf{Posture AUC versus inversion prefix length.} The prefix curves show a sharp late increase for SD~1.5 and Wukong. Table~\ref{tab:step_window} reports the full prefix and disjoint-window results.}
    \label{fig:step_window}
\end{figure}

%% file: tables/section6/snapshot.tex
\begin{table*}[!t]
\centering
\caption{\textbf{Ablation on stage-wise snapshot placement $\mathcal{T}_{\mathrm{snap}}$ for the spatial drift stream (AUC, \%).} Drift heads are fitted using a shared 25K-image diagnostic pool. AUCs for five sources and their mean are reported alongside the mean from a separate nine-source held-out evaluation of the same variants.}
\label{tab:snapshot}
\small
\setlength{\tabcolsep}{4pt}
\begin{tabular*}{\textwidth}{@{\extracolsep{\fill}}l c ccccc cc@{}}
\toprule
Snapshot Set $\mathcal{T}_{\mathrm{snap}}$ & Ch. & SD\,1.5 & Wuk. & SD\,1.4 & MJ-5 & Cham. & Mean (5) & 9-Src \\
\midrule
$\emptyset$ (round-trip only) & 8 & 88.6 & 85.8 & 88.1 & 74.9 & 61.7 & 79.8 & 73.1 \\
$\{15\}$ (mid only) & 12 & 94.3 & 94.6 & 94.5 & 72.9 & \textbf{71.0} & 85.5 & 77.0 \\
$\{6, 15, 24\}$ (default) & 20 & 96.3 & \textbf{96.3} & 96.4 & 76.4 & 66.7 & 86.4 & 78.0 \\
$\{3, 15, 27\}$ (wide) & 20 & \textbf{96.8} & \textbf{96.3} & \textbf{97.0} & \textbf{77.0} & 67.3 & \textbf{86.9} & \textbf{78.4} \\
$\{10, 15, 20\}$ (mid-dense) & 20 & 95.9 & \textbf{96.3} & 96.4 & 74.0 & 69.7 & 86.5 & \textbf{78.4} \\
\bottomrule
\end{tabular*}
\end{table*}

%% file: tables/section6/probe_family.tex
\begin{table}[!t]
\centering
\caption{\textbf{Posture AUC (\%) for two frozen probe configurations.} Both probes use the same logistic regression procedure on raw per-step features from 10K real ImageNet images and 10K SD~1.4 synthetic images.}
\label{tab:probe_family}
\small
\begin{tabular*}{\linewidth}{@{\extracolsep{\fill}}lcc@{}}
\toprule
Source & SD\,1.4 & PixArt-$\Sigma$ \\
\midrule
SD\,1.5 & \textbf{97.1} & 92.4 \\
Wukong & \textbf{98.1} & 93.7 \\
SD\,1.4 (diag.) & \textbf{97.4} & 92.0 \\
Midjourney v5 & 32.9 & \textbf{65.7} \\
Chameleon & 66.8 & \textbf{79.9} \\
\bottomrule
\end{tabular*}
\end{table}

%% file: sections/conclusion.tex
\section{Conclusion}\label{sec:conclusion}

This paper proposed \textsc{Manifold Signatures}, a cross-generator AI-generated image detector that uses a frozen diffusion model as a diagnostic probe to track how latent trajectories evolve during inversion, extracting complementary trajectory posture and spatial drift signatures. Extensive experiments demonstrate strong generalization across unseen open-weight generators, commercial synthesis systems, and realistic cross-dataset shifts, while controlled diagnostics clarify how directional and spatial signals distribute across diverse source-probe regimes. These findings indicate that reliable AI-generated image detection should move beyond static artifact memorization and instead analyze the intrinsic dynamics of the probe response itself. Overall, this work provides both an effective, high-specificity detector for identifying synthetic media in support of digital integrity, misinformation mitigation, and fraud prevention, and an interpretable, probe-relative, and regime-aware framework for open-world media forensics.

%% file: config/bibliography.tex
\bibliographystyle{bibliography/IEEEtranN}
\begingroup
\microtypecontext{expansion=references}
\setlength{\emergencystretch}{1em}
\hyphenpenalty=50
\exhyphenpenalty=50
\bibliography{bibliography/reference}
\endgroup